\pdfoutput=1
\documentclass[11pt,a4paper]{article}

\usepackage[utf8]{inputenc}
\usepackage[T1]{fontenc}
\usepackage{lmodern}
\usepackage[margin=1in]{geometry}
\usepackage{amsmath,amssymb,amsfonts}
\usepackage{booktabs}
\usepackage{graphicx}
\usepackage{multirow}
\usepackage{xcolor}
\usepackage{microtype}
\usepackage{placeins}
\usepackage{natbib}
\usepackage[colorlinks=true,citecolor=blue!60!black,linkcolor=blue!60!black,urlcolor=blue!60!black]{hyperref}

\newcommand{\R}{\mathbb{R}}
\newcommand{\E}{\mathbb{E}}
\newcommand{\Sp}{\mathbb{S}}
\newcommand{\RP}{\mathbb{RP}}
\newcommand{\Hyp}{\mathbb{H}}
\newcommand{\M}{\mathcal{M}}

\DeclareMathOperator{\arsinh}{arsinh}
\DeclareMathOperator{\Dist}{Dist}
\DeclareMathOperator{\MAP}{MAP}

\title{\textbf{Scale-Dependent Geometry of Language:\\From String Metrics to Spherical Similarity\\and Hyperbolic Macro-Structure}}

\author{
  Oleg Kiselev\\
  \small Innopolis University
}
\date{}

\begin{document}
\maketitle

\begin{abstract}
Natural language representations typically use a single metric space---Euclidean or spherical---regardless of granularity. We test a \emph{scale-dependent geometry hypothesis}: optimal text geometry shifts from edit metrics (orthography, morphology), through spherical geometry (words, sentences), to hyperbolic geometry at macro-document scales. We evaluate four fixed corpora---English (EN; 1,256 articles, plus 5 disjoint folds) and Russian (RU; 556 articles) Wikipedia, OpenAlex scientific papers (963 articles, 7,318 citations), and 261 non-Wikipedia Rhetorical Structure Theory (RST) documents across 22 genres (GUM)---alongside UniMorph, STS-B, SimLex-999, and AntSynNET. Across equal-dimension manifolds ($\E^d$, $\Sp^d$, $\RP^d$, $\Hyp^d$, $\M^d_\kappa$), we pair direct graph embeddings (Contour~A) with equal-capacity probes over five frozen (non-fine-tuned) transformers scaling 11M--335M parameters (Contour~B). Edit distance leads at the micro-scale ($\text{AUC}=0.999\text{--}1.000$) even against 335M encoders ($0.570$ on typos). Flat similarity graphs---including BM25 paragraphs and abstracts---remain spherical ($\kappa^*>0$ across all four corpora). Curvature turns negative at hyperlinks ($\kappa^*\in[-4.5,-1.8]$, 5/5 EN folds; $-2.63$ RU), citations ($-0.54$ at $d=8$; $-1.05$ at $d=4$), and single-document RST trees ($-3.89\pm 0.24$, 20/20 docs). Contrasting both contours exposes a \emph{distortion-vs.-noise regime}: $\Hyp^d$ cuts distortion 30--38\% on observed trees ($\Dist\approx 0.06\text{--}0.19$), while bounded $\Sp^d$ better regularizes noisy unseen-document predictions even at 335M ($\Dist\approx 0.36\text{--}0.48$).
\end{abstract}

\section{Introduction}
\label{sec:intro}

A foundational modeling choice in natural language processing is the ambient geometry assigned to text representations. Classic static word embeddings \citep{mikolov2013distributed,pennington2014glove} represent tokens in Euclidean space $\R^d$ while relying predominantly on cosine similarity at inference time, a directional inductive bias formalized explicitly on the unit hypersphere $\Sp^{d-1}$ by spherical text embeddings \citep{meng2019spherical} and contrastive sentence encoders \citep{reimers2019sentencebert,xiao2023cpack}. In parallel, geometric representation learning has argued that linguistic concepts organize hierarchically and are therefore better captured in negatively curved hyperbolic spaces $\Hyp^d$. Low-dimensional Poincar{\'e} and Lorentz embeddings reconstruct explicit lexical taxonomies such as WordNet with far lower distortion than Euclidean space \citep{nickel2017poincare,nickel2018learning}, motivating hyperbolic entailment cones \citep{ganea2018hyperbolic}, hyperbolic word embeddings \citep{tifrea2019poincare}, and hyperbolic document models \citep{dhingra2018embedding}. Yet empirical evidence across NLP tasks remains divided: hyperbolic models consistently excel on explicit hierarchies, whereas spherical cosine similarity often matches or surpasses hyperbolic heads on sentence similarity and retrieval benchmarks.

This divergence invites a structural question: \emph{does natural language admit a single best-fitting geometry, or does its effective metric change systematically with linguistic scale?} Consider how relationships between linguistic units transform as granularity increases from characters to full documents. At the micro-scale of orthography and inflectional morphology, surface variants, typographical errors, and inflected forms are governed by discrete character edits---insertions, deletions, substitutions, and transpositions---suggesting a string metric. Moving to the meso-scale of words, phrases, and sentences, local distributional co-occurrence and semantic paraphrase group expressions by shared topical direction while largely discounting vector magnitude, pointing toward positively curved angular geometry: either signed spherical space ($\Sp^d$) or unsigned real projective space ($\RP^d$, which identifies antipodal directions $\hat{x} \sim -\hat{x}$ as undirected semantic axes). At the macro-scale of discourse containment (\emph{corpus $\to$ topic $\to$ document $\to$ section $\to$ paragraph}) and associative hypertext networks, branching structure and heavy-tailed hub connectivity suggest negatively curved hyperbolic geometry ($\Hyp^d$).

Prior research has examined several facets of geometric variation in language and networks, providing the foundation for a systematic multi-scale test. To accommodate graphs mixing clustered and tree-like regions, \citet{gu2019learning} introduced mixed-curvature product spaces $\Sp^{d_1}\times\E^{d_2}\times\Hyp^{d_3}$, while \citet{bachmann2020constant} and \citet{skopek2020mixed} unified positive, zero, and negative constant curvatures within the smooth $\kappa$-stereographic model. In network science, \citet{krioukov2010hyperbolic} showed that complex networks combining strong clustering with heavy-tailed degree distributions induce an effective hyperbolic metric. Finite metric spaces have also been studied through model-free invariants, such as Gromov's four-point $\delta$-hyperbolicity \citep{gromov1987hyperbolic} and Ollivier--Ricci optimal-transport curvature \citep{ollivier2009ricci,lin2011ricci}, alongside topological analyses of pretrained embeddings \citep{khrulkov2020hyperbolic,draganov2024shape}. Within NLP, four recent studies are especially close to our inquiry: \citet{chen2021probing} apply Poincar{\'e} probes to BERT to recover sentence-internal syntax trees; \citet{bansal2021comparing} demonstrate that sufficiently high-dimensional Euclidean embeddings ($d \ge 50$) can match Poincar{\'e} embeddings on WordNet noun hypernymy; \citet{he2025helm} introduce \textsc{HELM}, an LLM architecture using a Mixture-of-Curvature Experts to route hidden representations across curvatures; and \citet{agourakis2026crosslinguistic} investigates curvature regimes and phase transitions within cross-linguistic semantic networks such as WordNet. At the same time, probing methodology warns that supervised lexical evaluations can be confounded by vocabulary memorization \citep{levy2015supervised} and probe-induced artifacts \citep{hewitt2019designing}, and controlled equal-dimension tests comparing signed $\Sp^d$ directly against antipodal $\RP^d$ on polarity-sensitive relations such as antonymy \citep{nguyen2017distinguishing} remain scarce.

Testing the scale-dependent geometry hypothesis across the full span from characters to documents requires overcoming three interrelated methodological confounds. Comparing separate datasets across scales conflates linguistic granularity with dataset construction---for instance, pitting a hand-curated taxonomy against a flat sentence-similarity benchmark. Probing only pretrained neural encoders conflates intrinsic linguistic structure with the encoder's cosine training objective. Finally, comparing graphs of mismatched density or evaluating splits with lexical or document overlap can produce spurious curvature shifts.

To address these confounds jointly, we organize our study around \textbf{two independent lines of evidence}, referred to throughout as \textbf{Contour~A} and \textbf{Contour~B}, built on four frozen corpora---multi-domain English (EN; 1,256 articles) and Russian (RU; 556 articles) Wikipedia, OpenAlex scientific papers (963 articles, 7,318 citations; \citealp{priem2022openalex}), and 261 non-Wikipedia Rhetorical Structure Theory (RST; \citealp{mann1988rst}) documents from the GUM corpus spanning 22 genres \citep{zeldes2017gum}---together with external gold benchmarks (UniMorph, SimLex-999, AntSynNET, and STS-B). Throughout, we use ``frozen'' in two distinct senses: our corpora are fixed, versioned snapshots archived with SHA-256 checksums so that every graph derives from identical text, whereas our neural encoders are pretrained transformers whose weights remain fixed without fine-tuning during head training. In \textbf{Contour~A}, we derive matched linguistic scale graphs directly from the \emph{same} corpus without pretrained neural encoders---explicitly separating flat paragraph and abstract similarity (BM25 $k$-NN) from hyperlinks, scientific citations, document hierarchies, and human-annotated RST discourse trees---and analyze them with model-free graph invariants and equal-intrinsic-dimension embeddings in $\E^d$, $\Sp^d$, $\RP^d$, Lorentz $\Hyp^d$, and the continuous-curvature manifold $\M^d_\kappa$. In \textbf{Contour~B}, we train equal-capacity geometric projection heads over five frozen transformers spanning a $30\times$ parameter range (11M to 335M)---including compact encoders (\texttt{bert-mini}, \texttt{bge-micro-v2}), an architecture-matched 12-layer pair differing only in pretraining objective (\texttt{bge-base-en-v1.5} vs.\ \texttt{bert-base-uncased}, plus intermediate layer~8), and a 24-layer large encoder (\texttt{bge-large-en-v1.5})---under strict group-disjoint splits with zero shared lemmas, words, or documents.

Taken together, our experiments confirm that natural language is geometrically multi-scale while refining a purely length-based intuition into a narrower structural boundary. Across equal-dimension float64 implementations validated against exact Ollivier--Ricci curvature ($\alpha = 0$), continuous optimal curvature $\kappa^*$ undergoes a consistent sign change in English (full corpus and 5/5 disjoint sub-corpora), Russian, OpenAlex scientific articles, and GUM RST documents: words, sentences, flat BM25 paragraphs, and flat scientific abstracts remain positively curved ($\kappa^* > 0$, with $\Sp^8$ achieving lower distortion than $\Hyp^8$ across every flat scale), whereas Wikipedia hyperlinks ($\kappa^* \in [-4.5, -1.8]$, 5/5 folds), scientific citation networks ($\kappa^*=-0.54$ at $d=8$, $-1.05$ at $d=4$), document hierarchies, and single-document RST discourse trees ($\kappa^*=-3.89\pm 0.24$, 20/20 documents without any synthetic root) turn negatively curved. Extending text length from sentences to paragraphs or abstracts lowers $\kappa^*$ monotonically without crossing zero; negative curvature emerges only when macro-relational or hierarchical organization enters. A density sweep spanning more than an order of magnitude in average degree ($\overline{\deg} \in [2.7, 31.8]$) demonstrates a double dissociation between graph sparsity and curvature sign across both Wikipedia and OpenAlex, and degree-preserving configuration-model nulls separate topological gains from heavy-tailed degree sequences. In Contour~B, discrete edit distance exceeds even 335M \texttt{bge-large-en-v1.5} on unseen typos ($0.999$ vs.\ $0.570$ frozen cosine and $0.703$ trained head), architecture-matched probing separates pretraining-objective effects from intrinsic geometry, and comparing observed trees (Contour~A) with frozen-encoder distance prediction on unseen Wikipedia articles and unseen GUM RST documents (Contour~B) reveals a \emph{distortion-vs.-noise regime} that persists through 335M parameters.

The remainder of the paper is organized as follows. Section~\ref{sec:geometry} formalizes the five equal-intrinsic-dimension manifolds, the dimensionless curvature normalization, and the model-free graph invariants and null controls. Section~\ref{sec:setup} details the four frozen corpora, the construction of the matched scale graphs in Contour~A, and the scaled zero-leakage neural probing benchmarks in Contour~B. Section~\ref{sec:results} presents the empirical findings: cross-linguistic Wikipedia curvature transitions and 5-fold stability (Section~\ref{sec:res_crossling}), dimension sweeps and out-of-sample link prediction (Section~\ref{sec:res_dims}), the density and null-model confound audit (Section~\ref{sec:res_confounds}), cross-domain generalization outside Wikipedia on OpenAlex scientific citations and GUM RST discourse (Section~\ref{sec:res_nonwiki}), and the scaled five-transformer Contour~B analysis reconciling observed and predicted structure (Section~\ref{sec:res_contour_b}). Section~\ref{sec:discussion} synthesizes these results, discusses remaining limitations and future directions, and states reproducibility details. Mathematical derivations, extended tables, and implementation specifications appear in Appendices~\ref{app:math}--\ref{app:repro}.

\section{Geometric Framework}
\label{sec:geometry}

\subsection{Equal-Intrinsic-Dimension Manifolds}
\label{sec:manifolds}

To compare constant-curvature geometries without confounding curvature with representational capacity, all five manifolds below share the exact same \emph{intrinsic} dimension $d$. Each manifold is implemented in float64 PyTorch with learnable curvature magnitude where applicable \citep{gu2019learning}; metric axioms, inter-model equivalences, and gradient continuity across $\kappa=0$ are checked by an automated test suite (Appendix~\ref{app:repro}).

The flat baseline is Euclidean space $\E^d$ ($K = 0$), where points $x, y \in \R^d$ carry the standard distance $d_{\E}(x,y) = \|x - y\|_2$. Moving to constant positive curvature $K = R^{-2} > 0$, we preserve intrinsic dimension $d$ by parameterizing spherical space $\Sp^d_K$ as unit vectors $\hat{x}, \hat{y} \in S^d \subset \R^{d+1}$ paired with a learnable radius $R = e^{\log R} > 0$, giving the geodesic distance
\begin{equation}
  d_{\Sp_K}(\hat{x}, \hat{y}) = R \arccos\!\bigl(\operatorname{clip}(\langle \hat{x}, \hat{y} \rangle,\, -1+\varepsilon,\, 1-\varepsilon)\bigr).
\end{equation}
From the same sphere we obtain real projective space $\RP^d_K$ as the antipodal quotient $S^d / \{\pm 1\}$, which identifies opposite directions $\hat{x} \sim -\hat{x}$ as a single undirected axis with geodesic distance
\begin{equation}
  d_{\RP_K}(\hat{x}, \hat{y}) = R \arccos\!\bigl(\operatorname{clip}(|\langle \hat{x}, \hat{y} \rangle|,\, 0,\, 1-\varepsilon)\bigr) \in \bigl[0, \tfrac{\pi}{2}R\bigr].
\end{equation}
Here we set the numerical clipping margin to $\varepsilon = 10^{-10}$ during gradient optimization ($\varepsilon = 10^{-12}$ when evaluating full pairwise distance matrices) and bound the learnable radius via $\log R \in [-4, 4]$. Contrasting $\Sp^d_K$ with $\RP^d_K$ at equal dimension directly tests whether linguistic similarity requires signed directional polarity or only unsigned axes.

For constant negative curvature $K = -R^{-2} < 0$, we use the hyperbolic Lorentz model $\Hyp^d_K$, representing points on the upper sheet of the unit hyperboloid $\mathcal{L}^d_{-1} = \{(x_0, \mathbf{x}_s) \in \R \times \R^d : -x_0^2 + \|\mathbf{x}_s\|_2^2 = -1,\, x_0 > 0\}$. Points are parameterized via unconstrained tangent vectors $v \in \R^d$ at the origin $o=(1,\mathbf{0})$ through the exponential map $x_0 = \cosh(\|v\|)$, $\mathbf{x}_s = \sinh(\|v\|)\frac{v}{\|v\|}$, with tangent norm clamped at $\|v\|_2 \le r_{\max}=10$ in unit-hyperboloid ($\mathcal{L}^d_{-1}$) radius units prior to scaling by $R$. To prevent floating-point cancellation when $x \approx y$ at large radii, we evaluate distance through the chordal Lorentz identity derived in Appendix~\ref{app:math}:
\begin{equation}
  d_{\Hyp_K}(x, y) = 2R \arsinh\!\left(\frac{1}{2}\sqrt{\max\!\bigl(0,\; \|\mathbf{x}_s - \mathbf{y}_s\|_2^2 - (x_0 - y_0)^2\bigr)}\right).
  \label{eq:lorentz}
\end{equation}

Finally, to let the optimizer choose both the sign and the magnitude of curvature continuously starting from flat space $\kappa = 0$, we implement the $\kappa$-stereographic manifold $\M^d_\kappa$ ($\kappa \in \R$) \citep{bachmann2020constant,skopek2020mixed}. Mapping tangent vectors $v \in \R^d$ via
\begin{equation}
  x = \begin{cases}
    \frac{2}{\sqrt{|\kappa|}}\tanh\!\bigl(\frac{\sqrt{|\kappa|}\|v\|}{2}\bigr)\frac{v}{\|v\|}, & \kappa < 0,\\
    v, & \kappa = 0,\\
    \frac{2}{\sqrt{\kappa}}\tan\!\bigl(\frac{\sqrt{\kappa}\|v\|}{2}\bigr)\frac{v}{\|v\|}, & \kappa > 0,
  \end{cases}
\end{equation}
and defining the conformal ratio
\begin{equation}
  W_\kappa(x,y) = \frac{\|x-y\|_2^2}{\bigl(1+\frac{\kappa}{4}\|x\|_2^2\bigr)\bigl(1+\frac{\kappa}{4}\|y\|_2^2\bigr)},
\end{equation}
yields the unified geodesic distance
\begin{equation}
  d_\kappa(x,y) = \begin{cases}
    \frac{2}{\sqrt{|\kappa|}} \arsinh\!\bigl(\frac{\sqrt{|\kappa|}}{2}\sqrt{W_\kappa(x,y)}\bigr), & \kappa < 0,\\
    \sqrt{W_0(x,y)} = \|x-y\|_2, & \kappa = 0,\\
    \frac{2}{\sqrt{\kappa}} \arcsin\!\bigl(\min(1-\varepsilon,\, \frac{\sqrt{\kappa}}{2}\sqrt{W_\kappa(x,y)})\bigr), & \kappa > 0.
  \end{cases}
  \label{eq:stereo}
\end{equation}
For $|\kappa| < 10^{-4}$, third-order Taylor expansions evaluate both the exponential map and $d_\kappa$ smoothly across $\kappa = 0$ (Appendix~\ref{app:math}); outside this interval, curvature is bounded to $\kappa \in [-25, 25]$, tangent norm is clamped to $10/\sqrt{|\kappa|}$ for $\kappa < 0$ and $(\pi - 0.15)/\sqrt{\kappa}$ for $\kappa > 0$, and $\arcsin$ uses $\varepsilon = 10^{-10}$. Because scaling all pairwise distances by a constant $\lambda > 0$ rescales sectional curvature by $\lambda^{-2}$, we normalize every graph's shortest-path matrix $D_G$ by its mean pairwise distance $\bar{d}_G$ before optimization. The resulting learned \emph{dimensionless curvature} $\kappa^* = \kappa \cdot \bar{d}_G^2$ is invariant to overall graph diameter and directly comparable across linguistic scales.

\subsection{Model-Free Graph Invariants and Null Controls}
\label{sec:invariants}

Prior to fitting any continuous embedding, we measure two intrinsic, model-free invariants on the largest connected component (LCC) of each unweighted graph $G=(V,E)$ and compare them against degree-preserving configuration-model null graphs $G_{\text{null}}$ produced via connected double-edge swaps.

Locally, we compute exact Ollivier--Ricci curvature $\kappa_{\text{OR}}(u,v) = 1 - W_1(\mu_u, \mu_v)$ on each edge $(u,v) \in E$, where $\mu_u$ is the uniform distribution over the neighbors $N(u)$ (laziness $\alpha = 0$) and the Wasserstein-1 optimal transport distance $W_1$ is solved via linear programming (SciPy HiGHS) under shortest-path ground costs. As shown in Appendix~\ref{app:math}, setting $\alpha = 0$ avoids a positive artifact on degree-1 leaf edges---where standard laziness $\alpha = 0.5$ gives $\kappa_{\text{OR}} = +1/\deg(v) > 0$ even on pure trees---and we summarize mean curvature over internal edges ($\deg(u), \deg(v) \ge 2$).

Globally, we quantify metric tree-likeness using Gromov's four-point $\delta$-hyperbolicity. Across $10{,}000$--$15{,}000$ randomly sampled distinct quadruples $(a,b,c,d)$, we order the three pairwise distance sums $S_{(1)} \le S_{(2)} \le S_{(3)}$ and compute the normalized mean defect
\begin{equation}
  \bar{q}_{\text{norm}} = \frac{1}{2|Q|\operatorname{diam}(G)}\sum_{Q} \bigl(S_{(3)} - S_{(2)}\bigr).
\end{equation}
Expressing this invariant relative to its degree-preserving null, $q_{\text{norm}}/q_{\text{null}}$, isolates topological tree-likeness from degree heterogeneity, with values below $1$ indicating stronger tree-likeness than degree-matched random graphs.

\section{Experimental Design}
\label{sec:setup}

\subsection{Frozen Multi-Scale Corpora and External Benchmarks}
\label{sec:corpora}

To avoid cross-dataset artifacts, all scale graphs in Contour~A are constructed from fixed, versioned Wikipedia snapshots collected deterministically across the same five thematic domains (\emph{biology, physics, computing, history, and music}). Our English data comprise an initial 417-article pilot snapshot (7,856 paragraphs, 22,500 sentences) used for full $d\in\{2,4,8,16\}$ sweeps and degree-control experiments, together with an expanded corpus of \textbf{1,256 articles}. To expand the pilot deterministically while keeping domains balanced, we rank all outgoing internal wikilinks from the 417 pilot articles within each domain by in-corpus citation count (excluding disambiguation, date, list, and generic geographic pages) and fetch the top-cited 1-hop targets per domain that contain at least two sections and four paragraphs, yielding 231--269 articles per domain (42,457 paragraphs, 127,462 sentences, 79,051 unique words, and 19,567 undirected internal wikilinks). To assess sampling variance without overlap, we also partition the 1,256 articles into \textbf{5 strictly disjoint sub-corpora} of 249--253 articles each, sharing zero articles across folds, and report Mean~$\pm$~SD estimates.

To test cross-linguistic stability on a morphologically rich Slavic language, we collect a Russian Wikipedia snapshot of \textbf{556 articles} spanning the same five domains (12,199 paragraphs, 32,422 sentences, and 88,191 unique wordforms), expanded from category seeds by the same 1-hop citation-ranked procedure.

To verify that our macro-scale findings are not specific to encyclopedic Wikipedia text, we collect two additional open non-Wikipedia corpora. First, from the \textbf{OpenAlex} scholarly graph \citep{priem2022openalex} we gather \textbf{963 English scientific articles} with full abstracts across five research areas (\emph{NLP/ML, complex networks, physics, molecular biology, and neuroscience/cognition}), using 50 highly cited seed articles per area expanded via the same deterministic citation-ranked 1-hop procedure over referenced works, yielding 7,318 undirected scientific citation edges. Second, from the \textbf{GUM} corpus \citep{zeldes2017gum} we collect all \textbf{261 non-Wikipedia Enhanced RST (eRST)} documents across 22 genres (\emph{news, fiction, academic, speech, interview, conversation, court, essay, letter, podcast, reddit, textbook, vlog, medical, legal, poetry}, and others), explicitly excluding Wikipedia- and Wikivoyage-derived genres (\texttt{bio} and \texttt{voyage}). These files contain 34,093 human-annotated Elementary Discourse Units (EDUs), primary Rhetorical Structure Theory trees \citep{mann1988rst}, and 1,342 secondary non-tree discourse edges.

Alongside these four corpora, Contour~B and micro-scale validation draw on four external gold benchmarks: UniMorph~4.0 for English (652,477 forms) and Russian (473,482 forms) \citep{batsuren2022unimorph}, STS-Benchmark (5,749 train / 1,500 dev / 1,379 test pairs) \citep{cer2017semeval}, SimLex-999 \citep{hill2015simlex}, and AntSynNET synonym/antonym pairs \citep{nguyen2017distinguishing} filtered strictly to zero word overlap between train (2,148 pairs) and test (3,914 pairs).

\subsection{Contour A: Matched Linguistic Scale Graphs}
\label{sec:contour_a_setup}

From each Wikipedia snapshot (EN and RU) we construct seven naturally connected scale graphs spanning micro to macro organization, indexed unambiguously as \texttt{M1}--\texttt{M6b}. On the two non-Wikipedia corpora we build the corresponding corpus-specific analogues using identical rules: words (\texttt{M2}), sentences or EDUs (\texttt{M3}), and flat abstracts or documents (\texttt{M4}), paired with scientific citations (\texttt{M5}) in OpenAlex and single-document eRST quasi-trees and primary RST trees (\texttt{M6a}, \texttt{M6b}) in GUM. At the micro-scale of surface form, \texttt{M1} (Orthography) connects alphabetic Wikipedia words (length $\ge 5$, frequency $\ge 4$ in EN and $\ge 3$ in RU) whenever their Damerau--Levenshtein edit distance satisfies $d_{\mathrm{DL}}(u,v) \le 2$ and normalized similarity $1 - d_{\mathrm{DL}}(u,v)/\max(|u|,|v|) \ge 0.72$ ($N=864$ in EN, $292$ in RU).

At the meso-scale and flat topical scales, we build three unweighted \emph{union (OR) symmetric $k$-NN graphs} ($k \in \{2,3,6\}$), placing an undirected edge between $i$ and $j$ whenever either node lies among the other's top-$k$ positive-similarity neighbors. Specifically, \texttt{M2} (Words PPMI) links the top $1{,}000$ most frequent content words (alphabetic tokens of length $\ge 3$, excluding standard English/Russian stop words, appearing in at least $5$ EN or $4$ RU articles) via local $\pm 5$ sentence-window positive pointwise mutual information (PPMI). To ensure balanced article and domain coverage at higher text granularities, sentences (length $\ge 8$ words) and paragraphs are sampled round-robin across alphabetically sorted articles (one unit per article per pass) until reaching $1{,}000$ units. Using these article-stratified samples, \texttt{M3} (Sentences TF-IDF) connects $1{,}000$ sentences ($\approx 22$ words per unit) via sublinear word 1--2-gram TF-IDF, and \texttt{M4} (Flat Paragraphs BM25) connects $1{,}000$ paragraphs ($\approx 110$ words per unit) via L2-normalized BM25 similarity, matching \texttt{M3} in both $N$ and $k$ to isolate text length from hierarchical organization.

At the macro-structural level, we construct three graphs that introduce cross-document links and discourse containment. First, \texttt{M5} (Article Wikilinks) is the undirected graph of human-authored internal Wikipedia hyperlinks among corpus articles ($N=271$ in the pilot, $1{,}229$ in expanded EN, and $536$ in RU), with no imposed tree structure. Second, \texttt{M6a} (Document Quasi-Tree) combines the multi-level containment hierarchy (\emph{Root $\to$ Domain $\to$ Subdomain $\to$ Article $\to$ Section $\to$ Paragraph}) with all real cross-article hyperlinks ($N=1{,}964$ EN, $1{,}470$ RU), introducing dense cross-branch cycles. Third, \texttt{M6b} (Document Hierarchy) retains the pure document containment tree without cross-article links.

For every scale graph, each manifold is optimized with Adam for 420 steps under a cosine learning-rate schedule (batch size 8,192 combining graph edges and sampled pairs, with a 35-step $\kappa=0$ warmup for $\M^d_\kappa$) using the scale-invariant squared relative distortion loss $\mathcal{L} = \mathbb{E}\bigl[(d_{\M}(u,v)/d_G(u,v) - 1)^2\bigr]$ \citep{gu2019learning}. In this \emph{transductive} setting---where embeddings are fitted directly to the target graph---we evaluate mean relative distortion $\Dist = \mathbb{E}[|d_{\M}/d_G - 1|]$, learned dimensionless curvature $\kappa^*$, and neighbor reconstruction Mean Average Precision ($\MAP$), computed by querying each node $u \in V$, ranking all remaining nodes $v \ne u$ by ascending embedding distance $d_{\M}(u,v)$, and averaging the Average Precision of retrieving the true 1-hop neighbors $N(u)$ across all nodes \citep{nickel2017poincare,gu2019learning}. To test out-of-sample generalization beyond transductive reconstruction, we also evaluate held-out link prediction ROC-AUC: we hold out 15\% of edges outside a deterministic minimum spanning tree (keeping the training graph connected), fit each manifold solely on the remaining graph, and score the held-out edges against an equal ($1{:}1$) number of uniformly sampled true non-edges from $V \times V \setminus E$ by negative distance $-d_{\M}(u,v)$. For comparison on the identical node texts, we also score zero-shot string metrics (normalized Damerau--Levenshtein and character 3-gram cosine).

\subsection{Contour B: Frozen Neural Encoders and Zero-Leakage Probes}
\label{sec:contour_b_setup}

To disentangle intrinsic corpus geometry from neural pretraining objectives and test stability across model scale, Contour~B evaluates five frozen transformers spanning a $30\times$ parameter range (11M to 335M), all loaded via exact \texttt{strict=True} pure-PyTorch weights with exact final-layer extraction: two compact models, \texttt{prajjwal1/bert-mini} (11M, 4 layers, 256-d Masked Language Model, mean pooling; \citealp{turc2019wellread}) and \texttt{TaylorAI/bge-micro-v2} (17M, 3 layers, 384-d contrastive cosine encoder, mean pooling; \citealp{xiao2023cpack}); an architecture-matched 12-layer, 768-d pair with identical WordPiece vocabulary differing solely in pretraining objective, \texttt{BAAI/bge-base-en-v1.5} (109M, contrastive cosine, official \texttt{[CLS]} pooling) and \texttt{google-bert/bert-base-uncased} (110M, pure MLM, mean pooling; \citealp{devlin2019bert}), evaluated at both its final layer~12 and intermediate layer~8 (\texttt{bert-base-L8}); and a 24-layer large encoder, \texttt{BAAI/bge-large-en-v1.5} (335M, 1024-d contrastive cosine, \texttt{[CLS]} pooling). Over frozen embeddings from each of these six encoder configurations, we train equal-capacity 2-layer GELU projection heads $\R^D \to \R^{128} \to \M^d$ ($d \in \{4,8,16\}$) into $\E^d, \Sp^d, \RP^d, \Hyp^d$, and $\M^d_\kappa$.

The projection heads are tested across six zero-leakage benchmarks covering the micro-to-macro progression. At the micro-scale, \texttt{B1a} (Typos; 720 test pairs) and \texttt{B1b} (UniMorph; 728 test pairs) enforce disjoint base words and disjoint lemmas between training and evaluation, with zero shared strings. At the lexical meso-scale, \texttt{B2a} (SimLex-999) measures word similarity via Spearman $\rho$, while \texttt{B2b} (AntSynNET, zero word overlap) tests synonym-vs.-antonym discrimination, directly contrasting signed $\Sp^d$ with antipodal $\RP^d$. At the sentence level, \texttt{B3} evaluates the official STS-Benchmark split (5,749 train / 1,379 test pairs, Spearman $\rho$). Finally, at the inductive macro-scale, we evaluate two disjoint document-tree prediction tasks: \texttt{B4a} (Unseen Wikipedia Hierarchy) splits 11,316 structural text nodes (articles, sections, and paragraphs) 70/30 \emph{by article} (880 train vs.\ 376 unseen test articles; 13,973 train / 4,980 test pairs), and \texttt{B4b} (Unseen GUM RST) splits the 261 non-Wikipedia GUM documents 70/30 \emph{by document} (183 train vs.\ 78 unseen test documents; 27,853 EDU nodes, 10,980 train / 4,680 test pairs), requiring each head to predict intra-document primary RST tree distance between EDUs from raw text embeddings alone.

\FloatBarrier
\section{Results}
\label{sec:results}

\subsection{Cross-Linguistic Curvature Transition and Disjoint-Fold Stability}
\label{sec:res_crossling}

\begin{figure}[t]
  \centering
  \includegraphics[width=\textwidth]{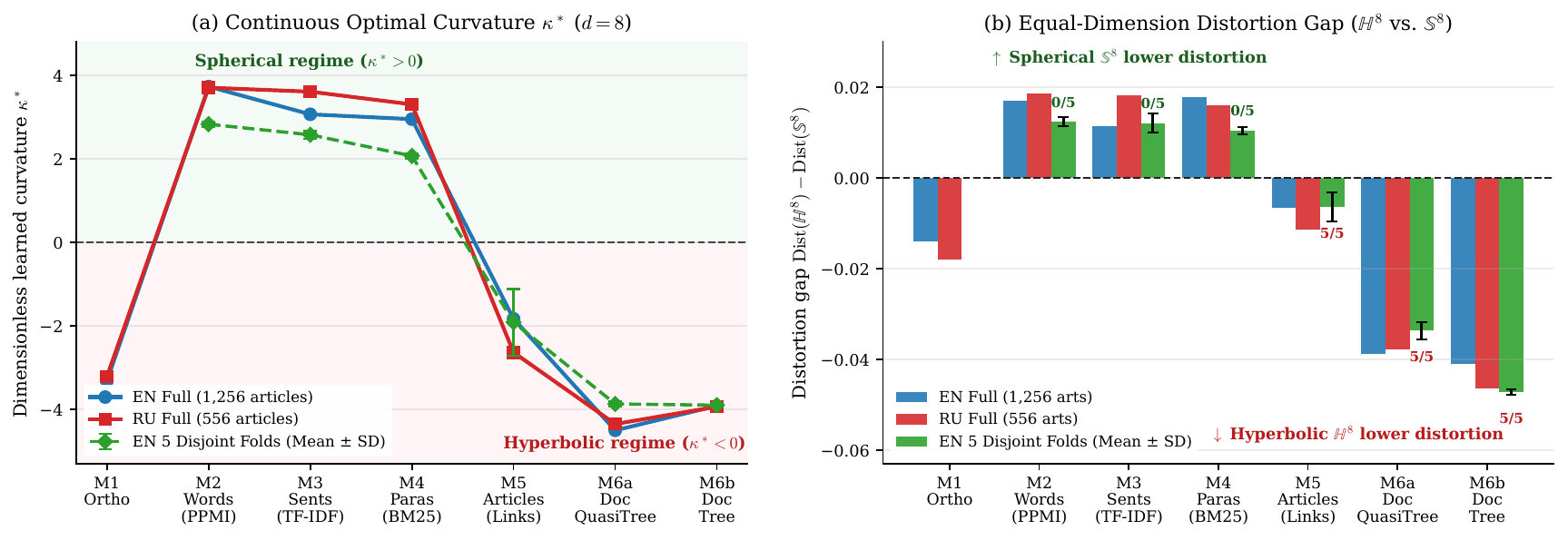}
  \caption{Cross-linguistic curvature transition at equal intrinsic dimension $d=8$. \textbf{(a)}~Dimensionless optimal curvature $\kappa^*$ across scales \texttt{M1}--\texttt{M6b} for expanded EN (1,256 articles), RU (556 articles), and 5 strictly disjoint EN sub-corpora (Mean $\pm$ SD). \textbf{(b)}~Distortion gap $\Dist(\Hyp^8)-\Dist(\Sp^8)$ (negative favors hyperbolic, positive favors spherical), with fold counts showing how many of 5 disjoint sub-corpora favor $\Hyp^8$ over $\Sp^8$.}
  \label{fig:crossling}
\end{figure}

\begin{table}[t]
\centering
\caption{Cross-linguistic scale comparison at $d=8$ for expanded EN (1,256 articles), RU (556 articles), and 5 strictly disjoint EN sub-corpora (Mean $\pm$ SD). Slash-separated entries $\Dist_{\Sp/\Hyp}$ and $\MAP_{\Sp/\Hyp}$ list spherical $\Sp^8$ first and hyperbolic $\Hyp^8$ second, with the better value bolded. For the 5 disjoint EN folds, $\kappa^*$~(neg) reports Mean $\pm$ SD alongside the fraction of folds yielding $\kappa^* < 0$, and $\Dist_{\Hyp}-\Dist_{\Sp}$~($\Hyp<\Sp$) reports the mean distortion gap alongside the fraction of folds where $\Hyp^8$ attains lower distortion than $\Sp^8$. On \texttt{M1} orthography, zero-shot Damerau--Levenshtein achieves $\MAP=1.000$ (EN) and $\text{ROC-AUC}=0.9998$ on RU UniMorph.}
\label{tab:crossling}
\footnotesize
\setlength{\tabcolsep}{3.5pt}
\resizebox{\textwidth}{!}{%
\begin{tabular}{@{}lrrrrrrrr@{}}
\toprule
& \multicolumn{3}{c}{EN Full ($N_{\text{art}}=1{,}256$)} & \multicolumn{3}{c}{RU Full ($N_{\text{art}}=556$)} & \multicolumn{2}{c}{EN 5 Disjoint Folds} \\
\cmidrule(lr){2-4}\cmidrule(lr){5-7}\cmidrule(lr){8-9}
Scale ($d=8$) & $\kappa^*$ & $\Dist_{\Sp/\Hyp}$ & $\MAP_{\Sp/\Hyp}$ & $\kappa^*$ & $\Dist_{\Sp/\Hyp}$ & $\MAP_{\Sp/\Hyp}$ & $\kappa^*$ (neg) & $\Dist_{\Hyp}-\Dist_{\Sp}$ ($\Hyp<\Sp$) \\
\midrule
\texttt{M1} Orthography        & $\mathbf{-3.31}$ & .086/\textbf{.072} & .828/\textbf{.841} & $\mathbf{-3.21}$ & .082/\textbf{.064} & .965/\textbf{.969} & --- & --- \\
\texttt{M2} Words (PPMI $k=3$) & $\mathbf{+3.73}$ & \textbf{.277}/.294 & .594/.600 & $\mathbf{+3.71}$ & \textbf{.287}/.305 & .569/.587 & $\mathbf{+2.83\pm.07}$ (0/5) & $+.0124\pm.0010$ (0/5) \\
\texttt{M3} Sents (TF-IDF $k=3$)& $\mathbf{+3.07}$ & \textbf{.248}/.260 & \textbf{.799}/.777 & $\mathbf{+3.61}$ & \textbf{.270}/.288 & \textbf{.804}/.798 & $\mathbf{+2.58\pm.09}$ (0/5) & $+.0121\pm.0021$ (0/5) \\
\texttt{M4} Paras (BM25 $k=3$) & $\mathbf{+2.95}$ & \textbf{.213}/.231 & \textbf{.728}/.726 & $\mathbf{+3.31}$ & \textbf{.242}/.259 & \textbf{.776}/.752 & $\mathbf{+2.07\pm.07}$ (0/5) & $+.0105\pm.0008$ (0/5) \\
\midrule
\texttt{M5} Articles (Links)   & $\mathbf{-1.83}$ & .155/\textbf{.148} & .356/\textbf{.425} & $\mathbf{-2.63}$ & .129/\textbf{.118} & .559/\textbf{.650} & $\mathbf{-1.91\pm.79}$ (5/5) & $-.0064\pm.0032$ (5/5) \\
\texttt{M6a} Doc QuasiTree     & $\mathbf{-4.50}$ & .166/\textbf{.128} & .333/\textbf{.473} & $\mathbf{-4.35}$ & .147/\textbf{.109} & .343/\textbf{.404} & $\mathbf{-3.87\pm.06}$ (5/5) & $-.0336\pm.0019$ (5/5) \\
\texttt{M6b} Doc Tree          & $\mathbf{-3.91}$ & .124/\textbf{.083} & .345/\textbf{.409} & $\mathbf{-3.93}$ & .120/\textbf{.074} & .387/\textbf{.506} & $\mathbf{-3.90\pm.02}$ (5/5) & $-.0472\pm.0006$ (5/5) \\
\bottomrule
\end{tabular}%
}
\end{table}

Figure~\ref{fig:crossling} and Table~\ref{tab:crossling} summarize our primary empirical finding: across English, Russian, and all five strictly disjoint English sub-corpora, optimal curvature undergoes a consistent sign change between flat similarity graphs and macro-structural graphs, with close numerical agreement between the two languages.

At the micro-scale boundary separating surface form from meaning, zero-shot Damerau--Levenshtein distance achieves $\MAP=1.000$ on \texttt{M1}, $\text{AUC}=0.999$ on English typos and UniMorph inflectional paradigms, and $\text{AUC}=0.9998$ across 500 Russian UniMorph lemmas, whereas continuous $d=8$ embeddings reach $\MAP=0.83\text{--}0.84$. Moving one step up to lexical co-occurrence (\texttt{M2}), string edit distance drops immediately to chance ($\MAP=0.030$, held-out link prediction $\text{AUC}=0.505$). When the global orthographic neighborhood graph itself is embedded into a continuous manifold, its optimal curvature is negative ($\kappa^*=-3.31$ EN, $-3.21$ RU; $q_{\text{norm}}/q_{\text{null}}=0.377$ EN, $0.337$ RU) because sparse morphological and orthographic chains branch like filaments rather than forming dense clusters.

Across all three flat distributional and topical scales---words (\texttt{M2}), sentences (\texttt{M3}), and \emph{flat BM25 paragraphs} (\texttt{M4})---optimal curvature stays positive ($\kappa^* = +2.83 \to +2.58 \to +2.07$ in 5-fold EN, 0/5 negative; $+3.71 \to +3.61 \to +3.31$ in RU), and spherical $\Sp^8$ yields lower distortion than hyperbolic $\Hyp^8$ in all 5/5 folds on every scale. Although $\kappa^*$ decreases monotonically from words to sentences to paragraphs in both languages and in every fold, extending unit length under flat topical similarity never crosses zero.

Curvature turns negative as soon as macro-relational or hierarchical organization enters. On human-authored Wikipedia article hyperlinks (\texttt{M5}), optimal curvature drops to $\kappa^* = -1.91 \pm 0.79$ across the 5 disjoint EN folds (5/5 negative; $-2.63$ in RU; $-1.83$ on full EN), while $\Hyp^8$ wins all 5/5 folds and raises neighbor reconstruction $\MAP$ by $+6.9$ percentage points (pp) on full EN ($+9.8$~pp at $d=16$) and $+9.1$~pp on RU. Incorporating document hierarchy---whether mixed with 1,381 real cross-article hyperlinks in \texttt{M6a} or isolated in \texttt{M6b}---deepens curvature further to $\kappa^* \in [-4.50, -3.91]$, cutting distortion by 23--38\% and lifting $\MAP$ by $+6.4$ to $+14.0$~pp relative to $\Sp^8$.

\subsection{Dimension Sweep and Out-of-Sample Link Prediction}
\label{sec:res_dims}

\begin{figure}[t]
  \centering
  \includegraphics[width=\textwidth]{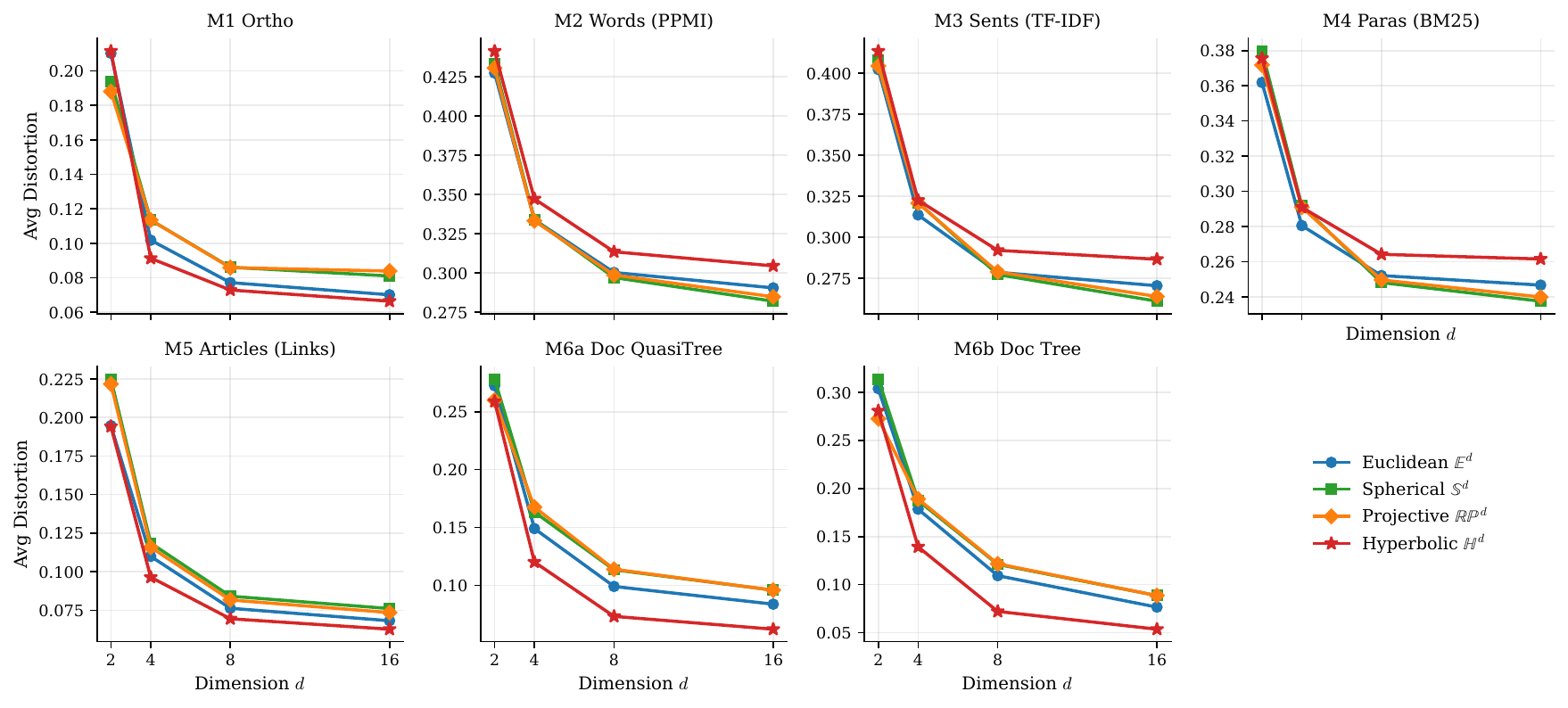}
  \caption{Equal-dimension sweep ($d \in \{2, 4, 8, 16\}$) on the 417-article EN corpus comparing mean relative distortion across $\E^d$, $\Sp^d$, $\RP^d$, and Lorentz $\Hyp^d$. On flat scales (\texttt{M2}, \texttt{M3}, \texttt{M4}), $\Sp^d$ and $\RP^d$ outperform $\Hyp^d$ at $d \ge 8$; on macro networks and hierarchies (\texttt{M5}, \texttt{M6a}, \texttt{M6b}), $\Hyp^d$ achieves the lowest distortion at every dimension.}
  \label{fig:dim_sweep}
\end{figure}

The separation between manifolds is not an artifact of choosing $d=8$. As Figure~\ref{fig:dim_sweep} illustrates across $d \in \{2,4,8,16\}$ (and Appendix Table~\ref{tab:en_expanded_dims} confirms on the 1,256-article corpus), on flat $k$-NN graphs (\texttt{M2}, \texttt{M3}, \texttt{M4}) hyperbolic $\Hyp^{16}$ trails spherical $\Sp^{16}$ by $0.022\text{--}0.026$ in distortion and loses $7\text{--}11$~pp in $\MAP$ (for example, on \texttt{M3} at $d=16$: $\Sp^{16}$ $\MAP=0.758$ vs.\ $\Hyp^{16}$ $0.685$). Conversely, on \texttt{M5}, \texttt{M6a}, and \texttt{M6b}, $\Hyp^d$ achieves the lowest distortion at every tested dimension, with the widest relative margins at $d=4$ and $d=8$.

\begin{table}[t]
\centering
\caption{Out-of-sample held-out link prediction ROC-AUC (15\% non-bridge edges held out, $d=8$) across all cyclic EN scale graphs. Best manifold per row is bolded (best overall underlined when a zero-shot string metric leads).}
\label{tab:lp}
\small
\begin{tabular}{@{}lrrrrrrr@{}}
\toprule
Scale Graph & Test Edges & Lev. & Char 3g & $\E^8$ & $\Sp^8$ & $\RP^8$ & $\Hyp^8$ \\
\midrule
\texttt{M1} Orthography        & 174 & \underline{1.000} & 0.997 & 0.973 & 0.973 & \textbf{0.974} & 0.972 \\
\texttt{M2} Words (PPMI)       & 648 & 0.505 & 0.514 & \textbf{0.673} & 0.661 & 0.661 & 0.661 \\
\texttt{M3} Sentences (TF-IDF) & 587 & 0.641 & \underline{0.937} & 0.769 & \textbf{0.771} & 0.770 & 0.759 \\
\texttt{M4} Paragraphs (BM25)  & 595 & 0.588 & \underline{0.881} & 0.846 & \textbf{0.852} & \textbf{0.852} & 0.839 \\
\texttt{M5} Articles (Links)   &  74 & 0.683 & 0.824 & 0.924 & 0.920 & 0.915 & \textbf{0.927} \\
\texttt{M6a} Doc QuasiTree     & 180 & 0.582 & 0.856 & 0.871 & 0.873 & 0.873 & \textbf{0.880} \\
\bottomrule
\end{tabular}
\end{table}

Held-out link prediction confirms that this ordering generalizes beyond transductive distance reconstruction. When 15\% of non-bridge edges are removed prior to fitting at $d=8$ (Table~\ref{tab:lp}), zero-shot Levenshtein leads on \texttt{M1} ($\text{AUC}=1.000$), Euclidean and spherical spaces lead across the flat scales \texttt{M2}--\texttt{M4} ($\Sp^8=0.771$ and $0.852$ vs.\ $\Hyp^8=0.759$ and $0.839$ on \texttt{M3} and \texttt{M4}), and hyperbolic embeddings take the lead on both \texttt{M5} ($\Hyp^8=0.927$ vs.\ $\Sp^8=0.920$) and \texttt{M6a} ($\Hyp^8=0.880$ vs.\ $\Sp^8=0.873$).

\subsection{Confound Audit: Density Double Dissociation and Degree-Preserving Nulls}
\label{sec:res_confounds}

\begin{figure}[t]
  \centering
  \includegraphics[width=\textwidth]{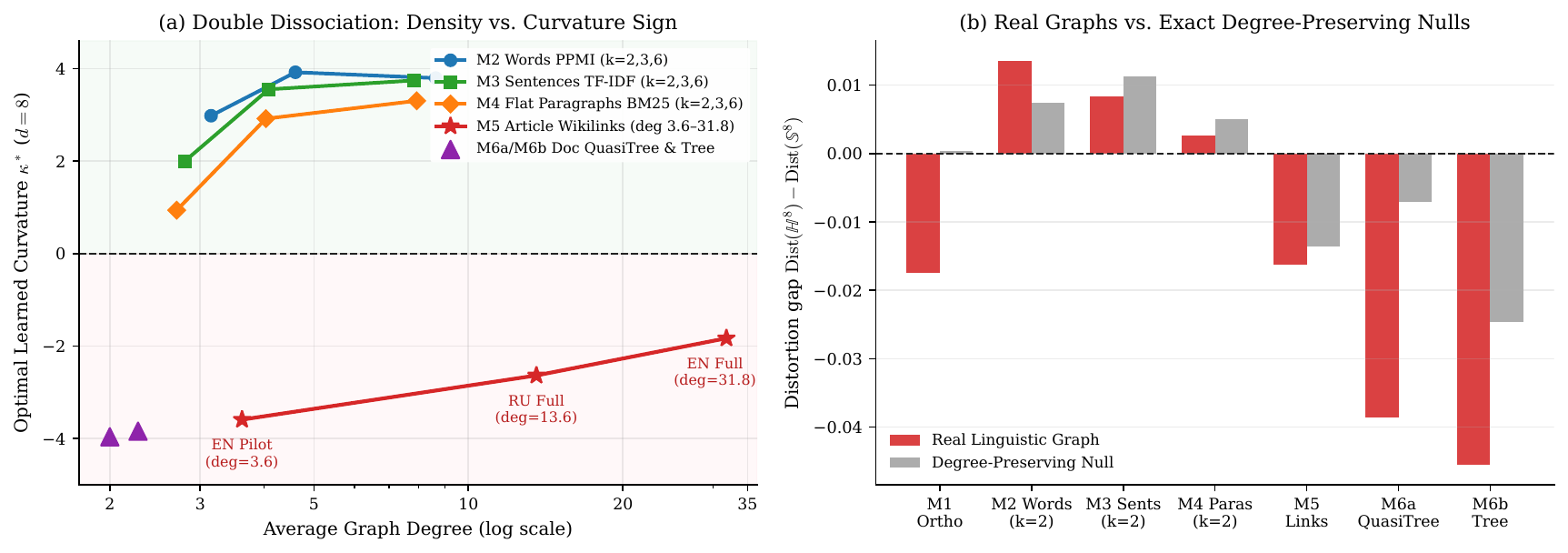}
  \caption{Controlling for density and degree-sequence confounds at $d=8$. \textbf{(a)}~Average degree vs.\ optimal curvature $\kappa^*$: sparse flat graphs ($k=2$, $\overline{\deg}=2.7\text{--}3.2$) remain spherical ($\kappa^*>0$), while article hyperlink graphs remain hyperbolic ($\kappa^*<0$) across a $9\times$ density span ($\overline{\deg}=3.6 \to 31.8$). \textbf{(b)}~Real graphs vs.\ exact degree-preserving configuration-model nulls.}
  \label{fig:confound}
\end{figure}

\begin{table}[t]
\centering
\caption{Sparse degree-matched ($k=2$) and degree-preserving null comparisons ($d=8$, 417-article EN corpus). Slash-separated entries list the real linguistic graph first and its degree-preserving configuration-model null second; bold indicates the lowest-distortion manifold per setting.}
\label{tab:confound}
\footnotesize
\setlength{\tabcolsep}{4pt}
\resizebox{\textwidth}{!}{%
\begin{tabular}{@{}lrrrrrrrr@{}}
\toprule
Graph ($d=8$) & $N_{\text{LCC}}$ & $\overline{\deg}$ & $\bar{d}_G$ & Clust. & $\kappa^*$ & $\Dist_{\E}$ & $\Dist_{\Sp}$ & $\Dist_{\Hyp}$ \\
\midrule
\texttt{M2} Words ($k=2$) / Null        & 997 & 3.15 & 6.73 / 6.33 & .066 / .003 & $+2.98$ / $+1.98$ & .231 / .236 & \textbf{.224} / \textbf{.235} & .238 / .242 \\
\texttt{M3} Sents ($k=2$) / Null        & 976 & 2.80 & 9.22 / 7.63 & .141 / .001 & $+2.00$ / $+2.46$ & .187 / .220 & \textbf{.186} / \textbf{.216} & .195 / .227 \\
\texttt{M4} Paras ($k=2$) / Null        & 956 & 2.70 & 11.8 / 8.29 & .218 / .001 & $+0.94$ / $+1.99$ & \textbf{.140} / \textbf{.203} & .144 / .204 & .146 / .209 \\
\midrule
\texttt{M1} Ortho / Null                & 808 & 2.88 & 12.7 / 6.51 & .269 / .005 & $-2.82$ / $+0.24$ & .073 / \textbf{.181} & .085 / .184 & \textbf{.067} / .185 \\
\texttt{M5} Links / Null                & 271 & 3.62 & 4.73 / 3.82 & .290 / .049 & $-3.59$ / $-3.35$ & .076 / .115 & .085 / .121 & \textbf{.069} / \textbf{.108} \\
\texttt{M6a} QuasiTree / Null           & 1338 & 2.27 & 7.36 / 8.06 & .014 / .000 & $-3.84$ / $-3.28$ & .097 / \textbf{.129} & .109 / .137 & \textbf{.071} / .130 \\
\texttt{M6b} Doc Tree / Null            & 1338 & 2.00 & 8.25 / 26.1 & .000 / .000 & $-3.96$ / $-2.84$ & .109 / .102 & .119 / .118 & \textbf{.073} / \textbf{.093} \\
\bottomrule
\end{tabular}%
}
\end{table}

A natural alternative explanation for the sign change in Figure~\ref{fig:crossling} is graph sparsity: negative curvature might simply arise whenever a graph becomes sparser and develops longer shortest paths. Figure~\ref{fig:confound} and Table~\ref{tab:confound} test this possibility directly and reveal a \textbf{double dissociation} between density and curvature sign.

In one direction, sparsifying flat similarity graphs does not push them into the hyperbolic regime. Setting $k=2$ lowers average degree in \texttt{M2}, \texttt{M3}, and \texttt{M4} to $\overline{\deg} = 2.70\text{--}3.15$---sparser than the pilot hyperlink graph (\texttt{M5}, $\overline{\deg}=3.62$) with substantially longer mean paths ($\bar{d}_G = 6.73\text{--}11.80$)---yet all three remain positively curved ($\kappa^* = +2.98, +2.00, +0.94$) with $\Sp^8$ or $\E^8$ outperforming $\Hyp^8$. In the opposite direction, making article hyperlink graphs substantially denser does not erase negative curvature. Expanding the corpora raises average degree in \texttt{M5} to $\overline{\deg}=13.57$ (RU) and $\overline{\deg}=31.84$ (full EN)---four to eleven times denser than $k=2$ paragraphs---yet optimal curvature remains negative ($\kappa^*=-2.63$ in RU; $-4.54$ at $d=4$ and $-1.83$ at $d=8$ in full EN), with $\Hyp^8$ retaining its lead in both distortion and $\MAP$.

Comparing each real graph against its exact degree-preserving configuration-model null (Figure~\ref{fig:confound}b and Table~\ref{tab:confound}) further separates degree heterogeneity from higher-order linguistic topology. On \texttt{M6a}, the hyperbolic distortion advantage ($\Dist_{\Hyp}-\Dist_{\Sp}=-0.0386$) is \textbf{5.4$\times$ larger} than in its degree-preserving null ($-0.0071$, where $\E^8$ leads), and on \texttt{M1} rewiring edges at fixed degree flips $\kappa^*$ from $-2.82$ to $+0.24$. On \texttt{M5}, heavy-tailed hub degrees already induce negative curvature in the null graph ($\kappa^*=-3.35$), consistent with the network geometry mechanism of \citet{krioukov2010hyperbolic}; real topical clustering ($6\times$ higher than null: $0.290$ vs.\ $0.049$) then reduces absolute hyperbolic distortion by a further 36\% ($0.069$ vs.\ $0.108$).

\subsection{Non-Wikipedia Generalization: Scientific Citations and RST Discourse}
\label{sec:res_nonwiki}

\begin{figure}[t]
  \centering
  \includegraphics[width=\textwidth]{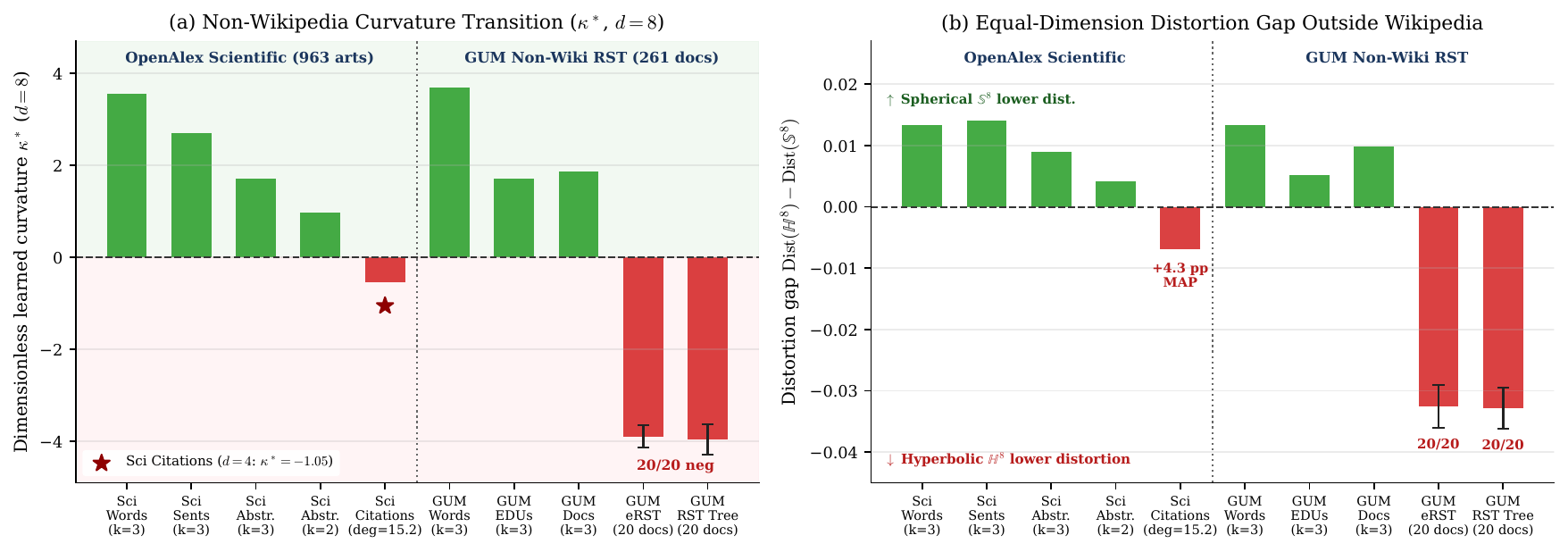}
  \caption{Cross-domain replication completely outside Wikipedia at $d=8$. \textbf{(a)}~Dimensionless optimal curvature $\kappa^*$ across OpenAlex scientific articles (963 papers, 7,318 citations) and GUM non-Wikipedia RST documents (261 documents across 22 genres; the two rightmost bars report Mean $\pm$ SD across 20 independent single-document RST trees with no synthetic corpus root). \textbf{(b)}~Equal-dimension distortion gap $\Dist(\Hyp^8)-\Dist(\Sp^8)$, showing spherical preference on every flat scale and hyperbolic preference on scientific citations and 20/20 individual RST discourse trees.}
  \label{fig:nonwiki}
\end{figure}

\begin{table}[t]
\centering
\caption{Non-Wikipedia Contour~A replication ($d=8$) on OpenAlex scientific papers (963 articles) and GUM non-Wikipedia RST documents (261 documents, 22 genres). Slash-separated entries $\Dist_{\Sp/\Hyp}$ and $\MAP_{\Sp/\Hyp}$ list $\Sp^8$ first and $\Hyp^8$ second (better value bolded). For GUM discourse trees, we evaluate the 20 largest documents stratified across 20 distinct genres individually without any synthetic corpus root (Mean $\pm$ SD, mean $N=345$ nodes per document).}
\label{tab:nonwiki}
\footnotesize
\setlength{\tabcolsep}{3.8pt}
\resizebox{\textwidth}{!}{%
\begin{tabular}{@{}lrrrrrrr@{}}
\toprule
Corpus / Scale ($d=8$) & $N_{\text{LCC}}$ & $\overline{\deg}$ & $\bar{d}_G$ & $\kappa^*$ & $\Dist_{\Sp/\Hyp}$ & $\MAP_{\Sp/\Hyp}$ & Null $\kappa^*$ \\
\midrule
OpenAlex Words (PPMI $k=3$)       & 1000 & 4.56 & 4.92 & $\mathbf{+3.56}$ & \textbf{.298}/.311 & .548/\textbf{.565} & $+3.61$ \\
OpenAlex Sents (TF-IDF $k=3$)     & 1000 & 4.17 & 6.22 & $\mathbf{+2.71}$ & \textbf{.239}/.253 & \textbf{.756}/.743 & $+4.17$ \\
OpenAlex Abstracts (BM25 $k=3$)   &  963 & 4.40 & 7.04 & $\mathbf{+1.72}$ & \textbf{.159}/.168 & \textbf{.723}/.705 & $+3.77$ \\
OpenAlex Abstracts (sparse $k=2$) &  950 & 3.03 & 11.1 & $\mathbf{+0.98}$ & \textbf{.120}/.125 & .868/\textbf{.878} & --- \\
OpenAlex Citations (non-tree)     &  633 & 15.2 & 3.80 & $\mathbf{-0.54}$ & .135/\textbf{.128} & .512/\textbf{.555} & $-3.24$ \\
\midrule
GUM Words (PPMI $k=3$)            & 1000 & 4.70 & 4.65 & $\mathbf{+3.69}$ & \textbf{.314}/.328 & .480/\textbf{.511} & $+3.16$ \\
GUM EDUs (TF-IDF $k=3$)           &  931 & 3.71 & 6.85 & $\mathbf{+1.72}$ & \textbf{.209}/.214 & .927/\textbf{.934} & $+2.44$ \\
GUM Flat Docs (BM25 $k=3$)        &  239 & 4.29 & 4.66 & $\mathbf{+1.87}$ & \textbf{.134}/.144 & .911/\textbf{.924} & $+1.86$ \\
GUM eRST QuasiTrees (20 docs)     &  345 & 2.04 & 7.45 & $\mathbf{-3.89\pm.24}$ (20/20) & .093/\textbf{.060} & .929/\textbf{.950} & --- \\
GUM Primary RST Trees (20 docs)   &  345 & 1.99 & 7.64 & $\mathbf{-3.96\pm.33}$ (20/20) & .094/\textbf{.061} & .929/\textbf{.949} & --- \\
\bottomrule
\end{tabular}%
}
\end{table}

To test whether the spherical-to-hyperbolic transition generalizes beyond encyclopedic Wikipedia text, Figure~\ref{fig:nonwiki} and Table~\ref{tab:nonwiki} repeat the matched single-corpus protocol on OpenAlex scientific papers and non-Wikipedia GUM RST documents.

On the 963 OpenAlex scientific articles, the flat similarity progression mirrors Wikipedia closely: words ($\kappa^*=+3.56$), abstract sentences ($+2.71$), and flat BM25 scientific abstracts ($+1.72$) drift monotonically downward while staying positive, with $\Sp^8$ achieving lower distortion than $\Hyp^8$ at every scale and leading on held-out link prediction for abstracts ($0.926$ vs.\ $0.924$). Lowering abstract connectivity to $k=2$ reduces average degree to $\overline{\deg}=3.03$ ($\bar{d}_G=11.1$) yet preserves positive curvature ($\kappa^*=+0.98$, $\Dist_{\Sp}=0.120 < \Dist_{\Hyp}=0.125$). Entering the undirected scientific citation graph among the same papers flips curvature to negative ($\kappa^*=-0.54$ at $d=8$ and $-1.05$ at $d=4$) despite being five times denser ($\overline{\deg}=15.2$, $\bar{d}_G=3.80$), replicating the density double dissociation outside Wikipedia while giving $\Hyp^8$ lower distortion ($0.128$ vs.\ $0.135$), $+4.3$~pp higher $\MAP$ ($0.555$ vs.\ $0.512$, and $+3.8$~pp at $d=16$), and higher held-out link prediction AUC ($0.944$ vs.\ $0.943$).

On the 261 non-Wikipedia GUM documents spanning 22 genres, flat word PPMI ($\kappa^*=+3.69$), EDU TF-IDF ($+1.72$), and flat document BM25 ($+1.87$) all remain spherical with $\Sp^8$ outperforming $\Hyp^8$. To test macro-discourse hierarchy without introducing any synthetic corpus-level root, we evaluate the 20 largest documents stratified across 20 distinct genres (including news, fiction, academic prose, court transcripts, speeches, interviews, conversations, letters, poetry, legal, and medical texts; mean $N=345$ EDU and internal rhetorical nodes per document) individually at $d=8$. Every single document turns negatively curved both with secondary non-tree discourse edges included (eRST quasi-trees: $\kappa^*=-3.89\pm 0.24$, 20/20 negative) and as pure primary RST trees ($\kappa^*=-3.96\pm 0.33$, 20/20 negative), with $\Hyp^8$ outperforming $\Sp^8$ on 20/20 documents, cutting distortion by 35\% ($0.060$ vs.\ $0.093$), and lifting $\MAP$ by $+2.1$~pp ($0.950$ vs.\ $0.929$).

\FloatBarrier
\subsection{Scaled Contour B: Five Transformers (11M--335M) and the Distortion-vs.-Noise Regime}
\label{sec:res_contour_b}

\begin{figure}[t]
  \centering
  \includegraphics[width=\textwidth]{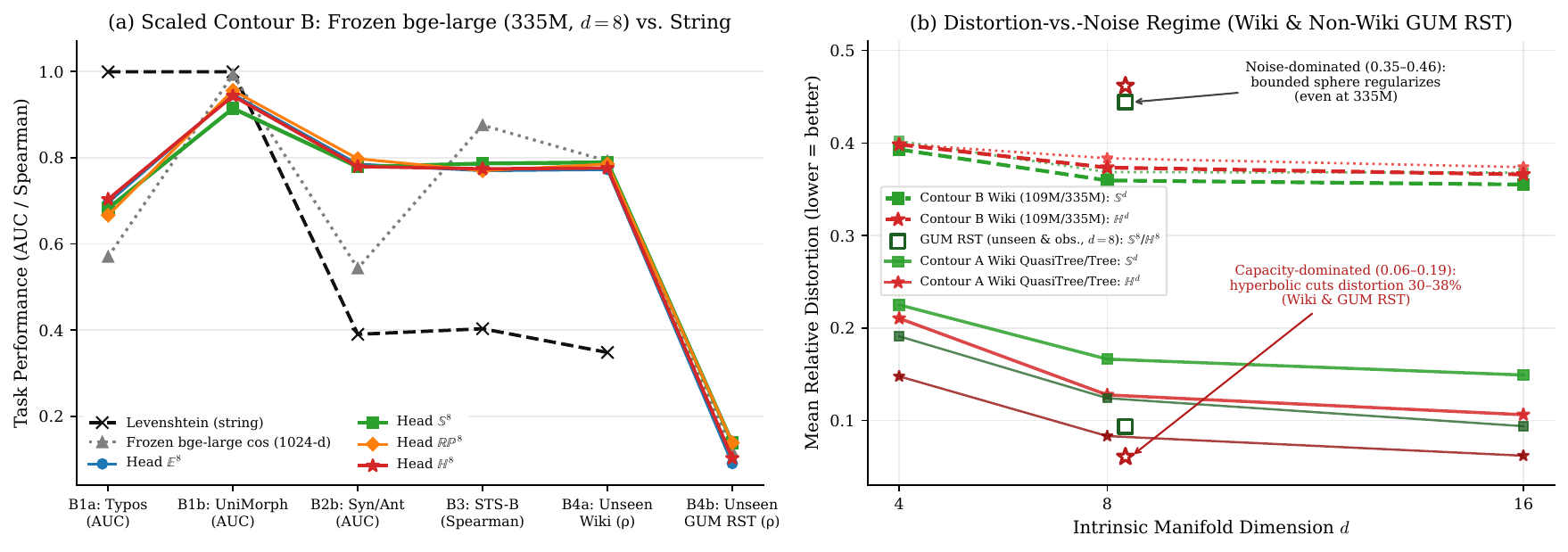}
  \caption{Scaled Contour~B neural probing and comparison with Contour~A. \textbf{(a)}~Equal-capacity $d=8$ heads over frozen 335M \texttt{bge-large-en-v1.5} vs.\ zero-shot Levenshtein across all six external and inductive benchmarks. \textbf{(b)}~The distortion-vs.-noise regime across model scale (109M and 335M) and domains (Wikipedia and non-Wikipedia GUM RST): hyperbolic $\Hyp^d$ cuts distortion 30--38\% on observed hierarchies (Contour~A, $\Dist=0.06\text{--}0.19$), while bounded $\Sp^d$ outperforms $\Hyp^d$ when estimation noise from frozen encoders dominates (Contour~B, $\Dist=0.35\text{--}0.48$).}
  \label{fig:contour_b}
\end{figure}

\begin{table}[t]
\centering
\caption{Selected Contour~B results ($d=8$) across the six frozen encoder configurations (five transformers spanning 11M to 335M parameters) under strict zero-leakage splits. Metrics are ROC-AUC (\texttt{B1a}, \texttt{B2b}) and Spearman $\rho$ (\texttt{B3}, \texttt{B4a}, \texttt{B4b}); for \texttt{B4a} and \texttt{B4b}, slash-separated entries report $\rho / \Dist$. Bold marks the best trained manifold per row (underlined when zero-shot Levenshtein leads overall). Complete six-configuration tables for \texttt{B1a}, \texttt{B1b}, \texttt{B2a}, \texttt{B2b} and full $d \in \{4,8,16\}$ sweeps for \texttt{B3} and \texttt{B4a} appear in Appendix Tables~\ref{tab:contour_b_micro}--\ref{tab:contour_b_full}.}
\label{tab:contour_b}
\footnotesize
\setlength{\tabcolsep}{3.6pt}
\resizebox{\textwidth}{!}{%
\begin{tabular}{@{}llrrrrrrr@{}}
\toprule
Task (Metric) & Encoder (Params) & Lev. & Froz.\ Cos & $\E^8$ & $\Sp^8$ & $\RP^8$ & $\Hyp^8$ & $\M^8_\kappa$ \\
\midrule
\texttt{B1a} Typos (AUC)          & \texttt{bert-mini} (11M)     & \underline{.999} & .192 & .720 & .608 & .643 & \textbf{.755} & --- \\
\texttt{B1a} Typos (AUC)          & \texttt{bert-base} (110M)    & \underline{.999} & .100 & .689 & .620 & .614 & \textbf{.696} & --- \\
\texttt{B1a} Typos (AUC)          & \texttt{bge-base} (109M)     & \underline{.999} & .618 & .676 & .624 & .658 & \textbf{.677} & --- \\
\texttt{B1a} Typos (AUC)          & \texttt{bge-large} (335M)    & \underline{.999} & .570 & .696 & .682 & .666 & \textbf{.703} & --- \\
\midrule
\texttt{B2b} Syn vs.\ Ant (AUC)   & \texttt{bert-base} (110M)    & .390 & .522 & .702 & \textbf{.710} & .708 & .707 & --- \\
\texttt{B2b} Syn vs.\ Ant (AUC)   & \texttt{bert-base-L8} (110M) & .390 & .504 & .722 & \textbf{.740} & .730 & .721 & --- \\
\texttt{B2b} Syn vs.\ Ant (AUC)   & \texttt{bge-base} (109M)     & .390 & .505 & .773 & .748 & \textbf{.777} & .753 & --- \\
\texttt{B2b} Syn vs.\ Ant (AUC)   & \texttt{bge-large} (335M)    & .390 & .543 & .785 & .778 & \textbf{.797} & .779 & --- \\
\midrule
\texttt{B3} STS-B ($\rho$)        & \texttt{bge-micro} (17M)     & .403 & .825 & \textbf{.731} & .719 & .708 & .724 & \textbf{.731} \\
\texttt{B3} STS-B ($\rho$)        & \texttt{bert-base} (110M)    & .403 & .473 & \textbf{.617} & .612 & .610 & .589 & .607 \\
\texttt{B3} STS-B ($\rho$)        & \texttt{bert-base-L8} (110M) & .403 & .496 & .602 & .633 & \textbf{.636} & .596 & .594 \\
\texttt{B3} STS-B ($\rho$)        & \texttt{bge-base} (109M)     & .403 & .864 & .746 & \textbf{.752} & .744 & .740 & .744 \\
\texttt{B3} STS-B ($\rho$)        & \texttt{bge-large} (335M)    & .403 & .875 & .770 & \textbf{.786} & .770 & .774 & .769 \\
\midrule
\texttt{B4a} Unseen Wiki ($\rho/\Dist$) & \texttt{bert-base} (110M)    & .348 & .720 & .763/.370 & .770/\textbf{.364} & \textbf{.772}/\textbf{.364} & .764/.371 & .763/.370 \\
\texttt{B4a} Unseen Wiki ($\rho/\Dist$) & \texttt{bge-base} (109M)     & .348 & .801 & .768/.378 & .777/.368 & \textbf{.780}/\textbf{.366} & .765/.384 & .767/.379 \\
\texttt{B4a} Unseen Wiki ($\rho/\Dist$) & \texttt{bge-large} (335M)    & .348 & .792 & .772/.372 & \textbf{.789}/\textbf{.359} & .785/.363 & .776/.373 & .772/.375 \\
\midrule
\texttt{B4b} Unseen GUM RST ($\rho/\Dist$) & \texttt{bert-base} (110M)    & --- & .113 & .089/.473 & \textbf{.116}/\textbf{.467} & \textbf{.116}/\textbf{.467} & .089/.471 & .088/.473 \\
\texttt{B4b} Unseen GUM RST ($\rho/\Dist$) & \texttt{bert-base-L8} (110M) & --- & .103 & .089/.483 & \textbf{.127}/.467 & \textbf{.127}/\textbf{.466} & .091/.479 & .089/.483 \\
\texttt{B4b} Unseen GUM RST ($\rho/\Dist$) & \texttt{bge-base} (109M)     & --- & .108 & .103/.472 & \textbf{.116}/\textbf{.454} & .115/\textbf{.454} & .105/.468 & .103/.471 \\
\texttt{B4b} Unseen GUM RST ($\rho/\Dist$) & \texttt{bge-large} (335M)    & --- & .118 & .090/.469 & .138/.444 & \textbf{.139}/\textbf{.442} & .103/.462 & .091/.468 \\
\bottomrule
\end{tabular}%
}
\end{table}

Turning to Contour~B, Table~\ref{tab:contour_b} and Figure~\ref{fig:contour_b} examine how the same five manifolds behave across five frozen transformers (six encoder configurations spanning 11M to 335M parameters; complete tables appear in Appendix Tables~\ref{tab:contour_b_micro}--\ref{tab:contour_b_full}). As a calibration check on our pure-PyTorch loader, raw frozen cosine similarity on official STS-B matches published benchmarks across the full BGE scaling ladder ($0.825$ for \texttt{bge-micro-v2}, $0.864$ for \texttt{bge-base-en-v1.5}, and $0.875$ for 335M \texttt{bge-large-en-v1.5}), compared to $0.473\text{--}0.545$ for non-contrastive MLM encoders.

At the micro-scale (\texttt{B1}; Table~\ref{tab:contour_b} and Appendix Table~\ref{tab:contour_b_micro}), scaling encoder size thirty-fold does not overcome subword fragility. On 1--2-edit unseen typos (\texttt{B1a}), frozen cosine drops to $0.100$ on 110M \texttt{bert-base-uncased} ($0.096$ at layer~8) and $0.570$ even on 335M \texttt{bge-large-en-v1.5}, while trained 8-d heads recover only to $0.650\text{--}0.755$---far behind zero-shot Damerau--Levenshtein ($0.999$). On regular inflectional paradigms (\texttt{B1b} UniMorph), where suffixes segment predictably, contrastive BGE encoders reach $0.989\text{--}0.994$ frozen cosine ($0.787$ on \texttt{bert-base} and $0.840$ on \texttt{bert-base-L8}), still trailing string edit distance ($0.999$).

At the sentence meso-scale (\texttt{B3}), the architecture-matched 12-layer pair (\texttt{bge-base-en-v1.5} vs.\ \texttt{bert-base-uncased}, both 768-d) separates pretraining effects from task geometry. On continuous STS-B similarity, signed $\Sp^d$ outperforms antipodal $\RP^d$ at every tested dimension ($d \in \{4,8,16\}$; Appendix Table~\ref{tab:contour_b_full}) on both \texttt{bge-base} ($d=8$: $0.752$ vs.\ $0.744$) and 335M \texttt{bge-large} ($d=8$: $0.786$ vs.\ $0.770$), leading all five manifolds at $d=4$ and $d=8$ before unconstrained $\E^{16}$ takes the lead at $d=16$. Replacing the contrastive objective with pure MLM (\texttt{bert-base-uncased}) shifts the $d=4, 8$ lead to $\E^d$ ($0.534, 0.617$), whereas probing intermediate layer~8 lifts angular head performance at $d=8$ ($\Sp^8=0.633$, $\RP^8=0.636$ vs.\ $\Hyp^8=0.596$) alongside SimLex-999 correlation ($0.236$ vs.\ $0.159$; Appendix Table~\ref{tab:contour_b_micro}).

At the lexical polarity level (\texttt{B2b}, zero-overlap AntSynNET; Table~\ref{tab:contour_b} and Appendix Table~\ref{tab:contour_b_micro}), raw frozen cosine sits near chance across all six encoder configurations ($0.470\text{--}0.543$), and trained manifold ordering splits cleanly by pretraining objective. Across all three non-contrastive MLM configurations, signed $\Sp^8$ outperforms $\RP^8$ (\texttt{bert-mini}: $0.630$ vs.\ $0.617$; \texttt{bert-base}: $0.710$ vs.\ $0.708$; \texttt{bert-base-L8}: $0.740$ vs.\ $0.730$). Empirically, on all three contrastive BGE configurations a two-layer nonlinear $\RP^8$ head achieves slightly higher AUC ($0.731\text{--}0.797$ vs.\ $\Sp^8$ $0.711\text{--}0.778$), indicating that separating synonyms from antonyms through orthogonality ($\theta = \pi/2$, the diameter of $\RP^d$) suffices for a nonlinear binary classifier without antipodal sign separation.

Finally, contrasting both inductive macro tasks (\texttt{B4a} and \texttt{B4b}) with Contour~A confirms the \emph{distortion-vs.-noise regime} across model scale and domain. On \texttt{B4a} (376 unseen Wikipedia articles), scaling from 11M to 335M improves Spearman $\rho$ from $0.707$ to $0.800$, yet relative distortion remains in the noise-dominated range ($\Dist = 0.355\text{--}0.404$, three to six times larger than in Contour~A), and bounded $\Sp^d$ still outperforms $\Hyp^d$ even on 335M \texttt{bge-large-en-v1.5} at both $d=8$ ($\rho=0.789, \Dist=0.359$ vs.\ $\Hyp^8$ $\rho=0.776, \Dist=0.373$) and $d=16$ ($\rho=0.800, \Dist=0.355$ vs.\ $\Hyp^{16}$ $\rho=0.790, \Dist=0.366$). The contrast is even cleaner on the non-Wikipedia GUM RST corpus (Figure~\ref{fig:contour_b}b): when the primary RST trees are observed directly in Contour~A (the \emph{capacity-dominated}, low-noise regime, $\Dist = 0.060\text{--}0.094$), $\Hyp^8$ beats $\Sp^8$ on 20/20 documents and cuts distortion by 35\%; when predicting distances in the \emph{same} RST trees on 78 unseen documents from frozen text embeddings (\texttt{B4b}, the \emph{noise-dominated} regime, $\Dist = 0.442\text{--}0.483$), bounded $\Sp^8$ and $\RP^8$ outperform $\Hyp^8$ on \textbf{6/6 encoder configurations} (on 335M \texttt{bge-large}: $\Sp^8$ $\rho=0.138, \Dist=0.444$ vs.\ $\Hyp^8$ $\rho=0.103, \Dist=0.462$).

\FloatBarrier
\section{Discussion and Conclusion}
\label{sec:discussion}

Our experiments support the view that natural language is geometrically multi-scale, while refining a purely length-based hypothesis into a narrower empirical summary:
\begin{quote}
\emph{Language transitions from discrete string metrics (micro-scale form) to positively curved spherical geometry $\Sp^d$ (meso-scale distributional similarity and flat paragraph/abstract topics), and shifts to negatively curved hyperbolic geometry $\Hyp^d$ when macro-relational networks or hierarchical discourse organization enter---provided structural relationships are observed in the capacity-dominated (low-noise) regime.}
\end{quote}

This synthesis accounts for two recurring tensions in geometric NLP. First, extending a flat bag-of-words retrieval graph from sentences to paragraphs or scientific abstracts does not by itself make hyperbolic geometry outperform cosine similarity: longer passages form tighter topical clusters that keep $\kappa^* > 0$, even as optimal curvature drifts downward toward zero. Second, hyperbolic embeddings reliably outperform Euclidean and spherical spaces on explicit hyperlink networks, scientific citation graphs, document hierarchies, and RST discourse trees (Contour~A) while losing to bounded spherical heads placed over frozen transformers for unseen-document tree inference (Contour~B): whenever semantic estimation noise ($\Dist \approx 0.36\text{--}0.48$) exceeds geometric capacity gains ($\Delta\Dist \approx 0.03\text{--}0.04$), bounded positive curvature acts as the stronger regularizer---a regime that persists across a $30\times$ increase in encoder size from 11M to 335M parameters.

Several boundaries remain and point to natural extensions. Our cross-linguistic evaluation covers two Indo-European languages (English and Russian); extending the same two-contour protocol to typologically distant agglutinative, polysynthetic, or logographic languages would test how morphological richness shifts the micro-to-meso boundary. In Contour~B, our five transformers (six encoder configurations) span 11M to 335M parameters under frozen shallow heads; evaluating multi-billion-parameter decoder-only LLMs and testing whether end-to-end hyperbolic fine-tuning can cross from the noise-dominated into the capacity-dominated regime remain open directions for future work.

\subsection*{Reproducibility and AI Assistance Statement}
All code, frozen open-license corpora, SHA-256 checksum manifests, automated unit tests, and raw CSV/JSON result tables are archived on Zenodo (\url{https://doi.org/10.5281/zenodo.25428484}). Artificial intelligence tools assisted with software engineering, experimental auditing, plotting, and manuscript drafting; the author takes full responsibility for the scientific hypotheses, methodological controls, verification of all quantitative claims, and final text.

\bibliographystyle{plainnat}
\bibliography{references}

\clearpage
\appendix

\section{Mathematical Verification Details}
\label{app:math}

For two points $x=(x_0,\mathbf{x}_s)$ and $y=(y_0,\mathbf{y}_s)$ on the unit hyperboloid $\mathcal{L}^d_{-1}$ satisfying $-x_0^2 + \|\mathbf{x}_s\|_2^2 = -1$, the Minkowski squared difference obeys
\begin{equation}
  \|\mathbf{x}_s - \mathbf{y}_s\|_2^2 - (x_0 - y_0)^2 = (-1) + (-1) - 2\langle x,y\rangle_{\mathcal{L}} = 2\bigl(-\langle x,y\rangle_{\mathcal{L}} - 1\bigr) = 4\sinh^2\!\left(\frac{d_{\Hyp_{-1}}(x,y)}{2}\right),
\end{equation}
yielding the chordal Lorentz distance in Eq.~\eqref{eq:lorentz} without catastrophic cancellation between $x_0 y_0$ and $\langle \mathbf{x}_s, \mathbf{y}_s \rangle$ when $x \approx y$ at large radii.

For the $\kappa$-stereographic manifold $\M^d_\kappa$, expanding both signed branches of Eq.~\eqref{eq:stereo} around $\kappa = 0$ produces the identical power series
\begin{align}
  \frac{2}{\sqrt{|\kappa|}} \operatorname{tan}_\kappa\!\left(\frac{\sqrt{|\kappa|}r}{2}\right) &= r\left(1 + \frac{\kappa r^2}{12} + \frac{\kappa^2 r^4}{120} + O(\kappa^3)\right), \\
  d_\kappa(x,y) &= \sqrt{W_\kappa}\left(1 + \frac{\kappa W_\kappa}{24} + \frac{3\kappa^2 W_\kappa^2}{640} + O(\kappa^3)\right),
\end{align}
ensuring $C^\infty$ continuity of both distances and $\partial d_\kappa / \partial \kappa$ across $\kappa = 0$. Automated tests check agreement (to $<10^{-5}$) between $\M^d_{-1}$ and Lorentz $\Hyp^d_{-1}$, $\M^d_0$ and $\E^d$, and $\M^d_{+1}$ and exact spherical $\exp_o$ distances, together with gradient continuity through $\kappa=0$.

Finally, to see why laziness $\alpha = 0$ is necessary in Ollivier--Ricci curvature on leaf-rich trees, consider a leaf edge $(u,v)$ with $\deg(u)=1$ and $\deg(v)=k \ge 2$. Under standard laziness $\alpha = 0.5$, $\mu_u = 0.5\delta_u + 0.5\delta_v$ and $\mu_v = 0.5\delta_v + \frac{0.5}{k}\delta_u + \frac{0.5(k-1)}{k}\mu_{N(v)\setminus\{u\}}$. Transporting the unmatched mass $0.5(1 - 1/k)$ from $u$ to $N(v)\setminus\{u\}$ over distance $2$ gives $W_1 = 1 - 1/k$, hence $\kappa_{\text{OR}}^{(0.5)}(u,v) = +1/k > 0$ on every leaf edge---biasing mean curvature positively even on pure trees. Setting $\alpha = 0$ places $\mu_u = \delta_v$, which transports uniformly over distance $1$ to $N(v)$ and gives $\kappa_{\text{OR}}^{(0)}(u,v) = 0$ on leaves, while preserving strictly negative curvature on internal tree edges ($\kappa_{\text{OR}}^{(0)} = -2 + 2/\deg(u) + 2/\deg(v) < 0$ for $\deg(u),\deg(v) \ge 3$) and positive curvature $(n-2)/(n-1)$ on cliques $K_n$.

\section{Extended Tables}
\label{app:extra}

\begin{table}[htbp]
\centering
\caption{Model-free intrinsic graph geometry on the 417-article EN pilot corpus (5 degree-preserving configuration-model nulls per graph, 15,000 Gromov quadruples, exact Ollivier--Ricci $\alpha=0$).}
\label{tab:intrinsic_full}
\small
\begin{tabular}{@{}lrrrrrrrr@{}}
\toprule
Scale Graph & $N_{\text{LCC}}$ & $\overline{\deg}$ & Clust. & $\mathrm{OR}_{\text{int}}$ & $\mathrm{OR}_{\text{null}}$ & $\bar{q}_{\text{norm}}$ & $\bar{q}_{\text{null}}$ & $q/q_{\text{null}}$ \\
\midrule
\texttt{M1} Orthography        &  808 & 2.88 & .269 & $-0.149$ & $-0.677$ & .0129 & .0319 & 0.404 \\
\texttt{M2} Words (PPMI $k=6$) & 1000 & 8.64 & .075 & $-0.990$ & $-1.129$ & .0542 & .0628 & 0.864 \\
\texttt{M3} Sents (TF-IDF $k=6$)& 1000 & 7.82 & .167 & $-0.813$ & $-1.186$ & .0632 & .0538 & 1.176 \\
\texttt{M4} Paras (BM25 $k=6$) & 1000 & 7.93 & .169 & $-0.715$ & $-1.185$ & .0652 & .0617 & 1.056 \\
\texttt{M5} Articles (Links)   &  271 & 3.62 & .290 & $-0.225$ & $-0.485$ & .0221 & .0298 & 0.742 \\
\texttt{M6a} Doc QuasiTree     & 1338 & 2.27 & .014 & $-0.836$ & $-0.472$ & .0301 & .0257 & 1.171 \\
\texttt{M6b} Doc Hierarchy     & 1338 & 2.00 & .000 & $-0.877$ & $-0.328$ & .0000 & .0000 & 0.000 \\
\bottomrule
\end{tabular}
\end{table}

\begin{table}[htbp]
\centering
\caption{Full dimension sweep ($d \in \{4, 8, 16\}$, formatted consistently as $d{=}4 / 8 / 16$ in every metric column) on the expanded 1,256-article EN corpus.}
\label{tab:en_expanded_dims}
\footnotesize
\setlength{\tabcolsep}{3.0pt}
\resizebox{\textwidth}{!}{%
\begin{tabular}{@{}lrrrrrrrrr@{}}
\toprule
Scale & $N_{\text{LCC}}$ & $\overline{\deg}$ & $\kappa^*$ ($4/8/16$) & $\Dist_{\E}$ & $\Dist_{\Sp}$ & $\Dist_{\RP}$ & $\Dist_{\Hyp}$ & $\MAP_{\Sp}$ ($4/8/16$) & $\MAP_{\Hyp}$ ($4/8/16$) \\
\midrule
\texttt{M1} Orthography & 864 & 2.90 & ${-}4.25/{-}3.31/{-}2.50$ & .098/.074/.070 & .115/.086/.085 & .111/.084/.086 & \textbf{.095}/\textbf{.072}/\textbf{.065} & .796/.828/.840 & \textbf{.811}/\textbf{.841}/\textbf{.843} \\
\texttt{M2} Words ($k=3$) & 1000 & 4.54 & ${+}3.44/{+}3.73/{+}3.87$ & \textbf{.308}/.278/.273 & .314/\textbf{.277}/\textbf{.261} & .314/.279/.265 & .321/.294/.292 & .155/.594/\textbf{.861} & \textbf{.179}/\textbf{.600}/.827 \\
\texttt{M3} Sents ($k=3$) & 1000 & 4.14 & ${+}2.69/{+}3.07/{+}3.30$ & \textbf{.276}/\textbf{.243}/.240 & .296/.248/\textbf{.233} & .296/.249/.236 & .289/.260/.260 & .296/\textbf{.799}/\textbf{.918} & \textbf{.329}/.777/.887 \\
\texttt{M4} Paras ($k=3$) & 1000 & 4.27 & ${+}2.38/{+}2.95/{+}3.06$ & \textbf{.239}/.215/.213 & .246/\textbf{.213}/\textbf{.206} & .245/.214/.208 & .253/.231/.232 & .314/\textbf{.728}/\textbf{.837} & \textbf{.320}/.726/.799 \\
\texttt{M5} Links & 1229 & 31.8 & ${-}4.54/{-}1.83/{-}0.41$ & .186/.149/\textbf{.137} & .196/.155/.143 & .195/.154/.142 & \textbf{.178}/\textbf{.148}/.139 & .208/.356/.509 & \textbf{.237}/\textbf{.425}/\textbf{.607} \\
\texttt{M6a} QuasiTree & 1964 & 3.41 & ${-}4.55/{-}4.50/{-}4.70$ & \textbf{.199}/.139/.121 & .225/.166/.149 & .221/.164/.147 & .210/\textbf{.128}/\textbf{.106} & .138/.333/.330 & \textbf{.220}/\textbf{.473}/\textbf{.490} \\
\texttt{M6b} Doc Tree & 1964 & 2.00 & ${-}4.48/{-}3.91/{-}3.79$ & .181/.113/.080 & .191/.124/.094 & .191/.124/.094 & \textbf{.148}/\textbf{.083}/\textbf{.062} & .259/.345/.370 & \textbf{.312}/\textbf{.409}/\textbf{.406} \\
\bottomrule
\end{tabular}%
}
\end{table}

\begin{table}[htbp]
\centering
\caption{Complete six-configuration Contour~B micro- and lexical-meso results ($d=8$): \texttt{B1a} Typos (ROC-AUC; Levenshtein $= 0.999$), \texttt{B1b} UniMorph (ROC-AUC; Levenshtein $= 0.999$), \texttt{B2a} SimLex-999 (frozen-cosine Spearman $\rho$), and \texttt{B2b} AntSynNET synonym-vs.-antonym discrimination (ROC-AUC; zero word overlap). Bold marks the highest trained manifold per row.}
\label{tab:contour_b_micro}
\footnotesize
\setlength{\tabcolsep}{4.0pt}
\resizebox{\textwidth}{!}{%
\begin{tabular}{@{}llrrrrrr@{}}
\toprule
Task & Encoder (Params) & SimLex $\rho$ & Froz.\ Cos & $\E^8$ & $\Sp^8$ & $\RP^8$ & $\Hyp^8$ \\
\midrule
\texttt{B1a} Typos (AUC)     & \texttt{bert-mini} (11M)     & .296 & .192 & .720 & .608 & .643 & \textbf{.755} \\
\texttt{B1a} Typos (AUC)     & \texttt{bge-micro} (17M)     & .608 & .621 & \textbf{.656} & .627 & .633 & .650 \\
\texttt{B1a} Typos (AUC)     & \texttt{bert-base} (110M)    & .159 & .100 & .689 & .620 & .614 & \textbf{.696} \\
\texttt{B1a} Typos (AUC)     & \texttt{bert-base-L8} (110M) & .236 & .096 & .672 & .674 & .677 & \textbf{.681} \\
\texttt{B1a} Typos (AUC)     & \texttt{bge-base} (109M)     & .571 & .618 & .676 & .624 & .658 & \textbf{.677} \\
\texttt{B1a} Typos (AUC)     & \texttt{bge-large} (335M)    & .568 & .570 & .696 & .682 & .666 & \textbf{.703} \\
\midrule
\texttt{B1b} UniMorph (AUC)  & \texttt{bert-mini} (11M)     & ---  & .925 & \textbf{.922} & .899 & .918 & .901 \\
\texttt{B1b} UniMorph (AUC)  & \texttt{bge-micro} (17M)     & ---  & .994 & \textbf{.960} & .941 & .951 & .933 \\
\texttt{B1b} UniMorph (AUC)  & \texttt{bert-base} (110M)    & ---  & .787 & .857 & .864 & \textbf{.874} & .828 \\
\texttt{B1b} UniMorph (AUC)  & \texttt{bert-base-L8} (110M) & ---  & .840 & \textbf{.915} & .871 & .901 & .880 \\
\texttt{B1b} UniMorph (AUC)  & \texttt{bge-base} (109M)     & ---  & .989 & .945 & .932 & \textbf{.952} & .937 \\
\texttt{B1b} UniMorph (AUC)  & \texttt{bge-large} (335M)    & ---  & .992 & .946 & .914 & \textbf{.956} & .943 \\
\midrule
\texttt{B2b} Syn vs.\ Ant    & \texttt{bert-mini} (11M)     & ---  & .470 & .615 & \textbf{.630} & .617 & .601 \\
\texttt{B2b} Syn vs.\ Ant    & \texttt{bge-micro} (17M)     & ---  & .514 & .710 & .711 & \textbf{.731} & .702 \\
\texttt{B2b} Syn vs.\ Ant    & \texttt{bert-base} (110M)    & ---  & .522 & .702 & \textbf{.710} & .708 & .707 \\
\texttt{B2b} Syn vs.\ Ant    & \texttt{bert-base-L8} (110M) & ---  & .504 & .722 & \textbf{.740} & .730 & .721 \\
\texttt{B2b} Syn vs.\ Ant    & \texttt{bge-base} (109M)     & ---  & .505 & .773 & .748 & \textbf{.777} & .753 \\
\texttt{B2b} Syn vs.\ Ant    & \texttt{bge-large} (335M)    & ---  & .543 & .785 & .778 & \textbf{.797} & .779 \\
\bottomrule
\end{tabular}%
}
\end{table}

\begin{table}[htbp]
\centering
\caption{Full $d \in \{4, 8, 16\}$ Contour~B sweep across all six frozen encoder configurations (11M to 335M) on STS-B (\texttt{B3}, Spearman $\rho$) and Unseen Wikipedia Hierarchy (\texttt{B4a}). For \texttt{B3}, slash-separated entries list $d{=}4 / 8 / 16$ with $\kappa^*$ shown at $d=8$; for \texttt{B4a}, slash-separated entries list Spearman $\rho / \Dist$. Bold marks the highest Spearman $\rho$ among trained manifolds per row.}
\label{tab:contour_b_full}
\footnotesize
\setlength{\tabcolsep}{3.5pt}
\resizebox{\textwidth}{!}{%
\begin{tabular}{@{}llrrrrrr@{}}
\toprule
Task / Encoder & $d$ & Froz.\ Cos & $\E^d$ & $\Sp^d$ & $\RP^d$ & $\Hyp^d$ & $\M^d_\kappa$ ($\kappa^*$) \\
\midrule
\texttt{B3} \texttt{bert-mini} (11M)     & 4 / 8 / 16 & .545 & .518 / .598 / .638 & .508 / \textbf{.601} / .635 & .510 / .590 / .628 & \textbf{.525} / .590 / \textbf{.652} & .516 / .594 / .632 ($-.12$) \\
\texttt{B3} \texttt{bge-micro} (17M)     & 4 / 8 / 16 & .825 & .643 / \textbf{.731} / \textbf{.788} & .634 / .719 / .763 & \textbf{.644} / .708 / .754 & .625 / .724 / .780 & .640 / \textbf{.731} / .787 ($-.05$) \\
\texttt{B3} \texttt{bert-base} (110M)    & 4 / 8 / 16 & .473 & \textbf{.534} / \textbf{.617} / .674 & .492 / .612 / \textbf{.676} & .495 / .610 / .672 & .516 / .589 / .666 & .532 / .607 / .666 ($-.23$) \\
\texttt{B3} \texttt{bert-base-L8} (110M) & 4 / 8 / 16 & .496 & \textbf{.530} / .602 / .686 & .525 / .633 / .680 & \textbf{.530} / \textbf{.636} / .669 & .522 / .596 / \textbf{.688} & .524 / .594 / .683 ($-.21$) \\
\texttt{B3} \texttt{bge-base} (109M)     & 4 / 8 / 16 & .864 & .632 / .746 / \textbf{.805} & \textbf{.670} / \textbf{.752} / .774 & .661 / .744 / .772 & .630 / .740 / .798 & .629 / .744 / \textbf{.805} ($-.18$) \\
\texttt{B3} \texttt{bge-large} (335M)    & 4 / 8 / 16 & .875 & .682 / .770 / \textbf{.814} & \textbf{.684} / \textbf{.786} / .806 & .662 / .770 / .792 & .660 / .774 / .803 & .679 / .769 / \textbf{.814} ($-.05$) \\
\midrule
\texttt{B4a} \texttt{bert-mini} (11M)     &  8 & .640 & .691/.405 & \textbf{.700}/.401 & \textbf{.700}/.401 & .683/.413 & .691 ($+.07$) \\
\texttt{B4a} \texttt{bert-mini} (11M)     & 16 & .640 & .694/.410 & \textbf{.707}/.404 & \textbf{.707}/.404 & .691/.410 & .694 ($+.08$) \\
\texttt{B4a} \texttt{bge-micro} (17M)     &  8 & .780 & \textbf{.744}/.386 & .743/.395 & .743/.394 & .739/.392 & \textbf{.744} ($+.20$) \\
\texttt{B4a} \texttt{bge-micro} (17M)     & 16 & .780 & .757/.382 & \textbf{.770}/.389 & \textbf{.770}/.389 & .752/.387 & .758 ($+.33$) \\
\texttt{B4a} \texttt{bert-base} (110M)    & 16 & .720 & .780/.358 & .778/.366 & .777/.367 & \textbf{.782}/.366 & .780 ($-.12$) \\
\texttt{B4a} \texttt{bert-base-L8} (110M) &  8 & .552 & .742/.377 & .745/.383 & .746/.383 & \textbf{.750}/.375 & .746 ($-.99$) \\
\texttt{B4a} \texttt{bert-base-L8} (110M) & 16 & .552 & .746/.381 & \textbf{.755}/.387 & \textbf{.755}/.387 & .754/.388 & .746 ($-.38$) \\
\texttt{B4a} \texttt{bge-base} (109M)     &  4 & .801 & .703/.413 & .722/.402 & \textbf{.731}/.388 & .723/.399 & .705 ($-.86$) \\
\texttt{B4a} \texttt{bge-base} (109M)     & 16 & .801 & .790/.374 & \textbf{.792}/.368 & .791/.367 & .782/.374 & .789 ($-.01$) \\
\texttt{B4a} \texttt{bge-large} (335M)    &  4 & .792 & .717/.402 & .718/.393 & \textbf{.725}/.390 & .724/.398 & .720 ($-1.26$) \\
\texttt{B4a} \texttt{bge-large} (335M)    & 16 & .792 & .790/.364 & \textbf{.800}/.355 & .799/.356 & .790/.366 & .789 ($-.28$) \\
\bottomrule
\end{tabular}%
}
\end{table}

\FloatBarrier
\section{Implementation and Reproducibility Summary}
\label{app:repro}

All experiments ran on macOS (Apple M4 Pro, 64\,GB RAM) using Python~3.14.3, PyTorch~2.12.0 (MPS for transformer encoding, float64 CPU for Riemannian optimization), NumPy~2.4.2, SciPy~1.17.0, NetworkX~3.6.1, scikit-learn~1.8.0, and RapidFuzz~4.0.1. Frozen raw corpora, external benchmarks, model checkpoints, and processed datasets are recorded with byte sizes and SHA-256 checksums in \texttt{data/manifest.json}. Twelve automated unit tests (\texttt{tests/test\_pipeline.py}) check all metric axioms (positivity, symmetry, zero diagonal, triangle inequality), agreement of $\M^d_\kappa$ with $\Hyp^d$, $\E^d$, and $\Sp^d$, gradient continuity across $\kappa=0$, antipodal identification in $\RP^d$, tree-vs.-clique Ollivier--Ricci signs, degree-sequence preservation in null models, exact transformer layer indexing, and zero group/text overlap across all inductive splits.

\end{document}